\documentclass[10pt,twocolumn,letterpaper]{article}

\usepackage[pagenumbers]{cvpr}

\usepackage[table]{xcolor}
\usepackage{booktabs}
\usepackage{pifont}
\usepackage{makecell}
\definecolor{yesbg}{HTML}{E3F4E1}   %
\definecolor{yesfg}{HTML}{2E7D32}   %
\definecolor{nobg}{HTML}{FBE4E2}    %
\definecolor{nofg}{HTML}{C0392B}    %
\definecolor{oursbg}{HTML}{E8F0FB}  %
\definecolor{groupfg}{HTML}{6B7280} %
\newcommand{\yes}{\cellcolor{yesbg}\textcolor{yesfg}{\ding{51}}}
\newcommand{\no}{\cellcolor{nobg}\textcolor{nofg}{\ding{55}}}

\usepackage{booktabs}
\usepackage[table]{xcolor}
\usepackage{graphicx}
\usepackage{adjustbox}
\usepackage{placeins}
\usepackage{tabularx}
\usepackage{colortbl}
\usepackage{multirow}
\providecommand{\venue}[1]{\,{\scriptsize(#1)}}
\usepackage[table]{xcolor}
\usepackage{xspace}
\newcommand{\method}{\textsc{Vamana4D}\xspace}
\definecolor{bestcell}{HTML}{FFB3B3}
\definecolor{secondcell}{HTML}{FFD9B3}
\definecolor{thirdcell}{HTML}{FFF7B3}

\newcommand{\best}[1]{\cellcolor{bestcell}#1}
\newcommand{\second}[1]{\cellcolor{secondcell}#1}
\DeclareRobustCommand{\capbest}[1]{%
    {\setlength{\fboxsep}{1pt}\smash{\colorbox{bestcell}{#1}}}}
\DeclareRobustCommand{\capsecond}[1]{%
    {\setlength{\fboxsep}{1pt}\smash{\colorbox{secondcell}{#1}}}}

\usepackage{microtype}
\makeatletter
\def\cvprsection{\@startsection {section}{1}{\z@}
   {-7pt plus -1pt minus -1pt}{4pt} {\large\bf}}
\def\cvprsubsection{\@startsection {subsection}{2}{\z@}
   {-5pt plus -1pt minus -1pt}{3pt} {\elvbf}}
\g@addto@macro\normalsize{%
  \setlength\abovedisplayskip{4pt plus 1pt minus 2pt}%
  \setlength\belowdisplayskip{4pt plus 1pt minus 2pt}%
  \setlength\abovedisplayshortskip{1pt plus 1pt}%
  \setlength\belowdisplayshortskip{2pt plus 1pt minus 1pt}}
\makeatother
\setlist[itemize]{topsep=3pt,partopsep=0pt,itemsep=1pt,parsep=0pt}
\renewcommand{\topfraction}{0.95}
\renewcommand{\dbltopfraction}{0.95}
\renewcommand{\bottomfraction}{0.8}
\renewcommand{\textfraction}{0.05}
\renewcommand{\floatpagefraction}{0.9}
\renewcommand{\dblfloatpagefraction}{0.9}


\makeatletter
\extrafloats{20}
\newif\ifpinfl@due
\def\pinfl@full{full}\def\pinfl@left{left}\def\pinfl@right{right}
\let\pinfl@elt\relax
\gdef\pinfl@pending{}
\def\pinfl@register{%
  \xdef\pinfl@pending{\pinfl@pending
    \pinfl@elt{\@currbox}{\pinfl@tpage}{\pinfl@tcol}}}
\def\pinfl@end@float{%
  \@endfloatbox
  \ifnum\@floatpenalty<\z@ \@largefloatcheck \pinfl@register \fi}
\def\pinfl@end@dblfloat{%
  \@endfloatbox
  \ifnum\@floatpenalty<\z@
    \@largefloatcheck \global\dp\@currbox1sp \pinfl@register
  \fi}
\newenvironment{pinnedfloat}[2]{%
  \par
  \edef\pinfl@tpage{\number#1}\edef\pinfl@tcol{#2}%
  \ifx\pinfl@tcol\pinfl@full\else\ifx\pinfl@tcol\pinfl@left\else
    \ifx\pinfl@tcol\pinfl@right\else
      \PackageError{pinnedfloat}{Column must be full, left or right}{}%
  \fi\fi\fi
  \let\end@float\pinfl@end@float
  \let\end@dblfloat\pinfl@end@dblfloat
}{\par\ignorespacesafterend}
\def\pinfl@inject#1{%
  \begingroup
    \toks@{}\@temptokena{}%
    \def\pinfl@elt##1##2##3{%
      \pinfl@duefalse
      \def\reserved@a{##3}%
      \ifnum#1=\z@
        \ifx\reserved@a\pinfl@full
          \ifnum\c@page<##2 \else \pinfl@duetrue \fi
        \fi
      \else
        \ifx\reserved@a\pinfl@left
          \ifnum\c@page>##2 \pinfl@duetrue \fi
          \ifnum\c@page=##2 \if@firstcolumn \pinfl@duetrue \fi\fi
        \fi
        \ifx\reserved@a\pinfl@right
          \ifnum\c@page>##2 \pinfl@duetrue \fi
          \ifnum\c@page=##2 \if@firstcolumn\else \pinfl@duetrue \fi\fi
        \fi
      \fi
      \ifpinfl@due
        \toks@\expandafter{\the\toks@\@elt##1}%
      \else
        \@temptokena\expandafter{\the\@temptokena\pinfl@elt{##1}{##2}{##3}}%
      \fi}%
    \pinfl@pending
    \let\@elt\relax \let\pinfl@elt\relax
    \xdef\pinfl@pending{\the\@temptokena}%
    \xdef\@deferlist{\the\toks@\@deferlist}%
  \endgroup}
\AtBeginDocument{%
  \let\pinfl@orig@startcolumn\@startcolumn
  \def\@startcolumn{\pinfl@inject\@ne\pinfl@orig@startcolumn}%
  \let\pinfl@orig@startdblcolumn\@startdblcolumn
  \def\@startdblcolumn{\pinfl@inject\z@\pinfl@orig@startdblcolumn}}
\def\pinfl@flush{%
  \begingroup
    \toks@{}%
    \def\pinfl@elt##1##2##3{%
      \PackageWarningNoLine{pinnedfloat}{A float pinned to page ##2 was
        only released at the end of the document}%
      \toks@\expandafter{\the\toks@\@elt##1}}%
    \pinfl@pending
    \let\@elt\relax
    \xdef\@deferlist{\@deferlist\the\toks@}%
    \gdef\pinfl@pending{}%
  \endgroup}
\AtEndDocument{\pinfl@flush}
\makeatother

\newcommand{\qlfont}{\fontsize{\the\dimexpr 15.93\unitlength\relax}{\the\dimexpr 18\unitlength\relax}\selectfont}
\newcommand{\qlcol}[3]{\put(#1,#2){\makebox(0,0)[b]{\qlfont\smash{#3}}}}
\newcommand{\qlrow}[3]{\put(#1,#2){\rotatebox{90}{\makebox(0,0)[b]{\qlfont\smash{#3}}}}}
\newcommand{\qualfigure}[6]{%
  \setlength{\unitlength}{\dimexpr\linewidth/#1\relax}%
  \begin{picture}(#1,#2)
    \put(#3,#4){#5}
    #6
  \end{picture}}

\definecolor{cvprblue}{rgb}{0.21,0.49,0.74}
\usepackage[pagebackref,breaklinks,colorlinks,allcolors=cvprblue]{hyperref}

\providecommand{\linenumbers}{}
\providecommand{\nolinenumbers}{}

\def\confName{CVPR}
\def\confYear{2027}

\title{\method: Compact 4D Gaussian Splatting from Casual Videos}

\author{%
Vinayak Gupta$^{1,*}$ \quad
Dae Yeol Lee$^{2}$ \quad
Ashish Tiwari$^{2}$ \quad
Guan-Ming Su$^{2}$ \quad
Jia-Bin Huang$^{1}$\\[1mm]
$^{1}$University of Maryland, College Park \qquad
$^{2}$Dolby Laboratories\\\\[1mm]
\href{https://vamana4d.github.io}{\texttt{\Large{https://vamana4d.github.io}}}
}

\begin{document}

\twocolumn[{%
\renewcommand\twocolumn[1][]{#1}%
\maketitle\vspace{-5mm}
\centering
\includegraphics[width=\textwidth]{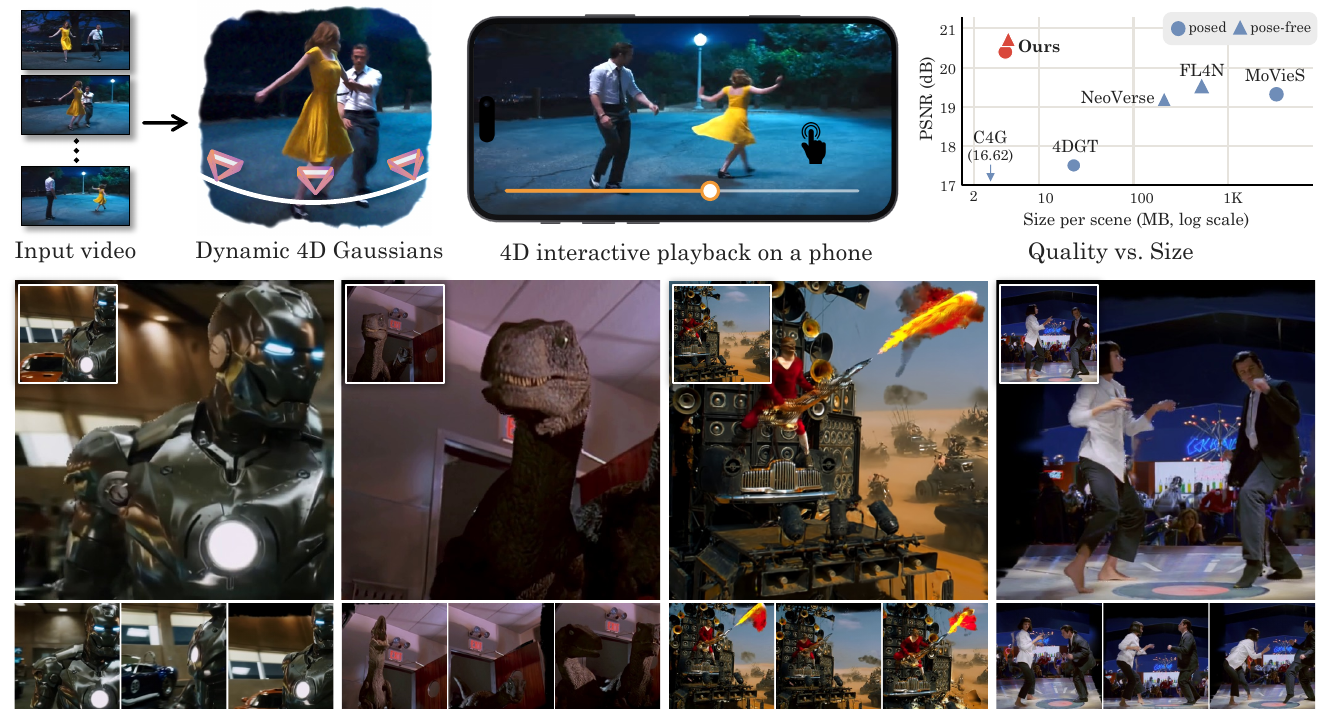}
\vspace{-6mm}
\captionof{figure}{%
\textbf{\method} turns unposed monocular videos into compact 4D scenes for interactive phone playback.
\textbf{Top.} A feed-forward pass predicts a compact 4D representation, and standard video codecs compress it to 4.3~MB (16~Mbps).
Optional test-time refinement improves quality further.
In the feed-forward comparison (right), \method{} surpasses the strongest baseline in each setting (posed and pose-free) by 1.2~dB in mean PSNR, while being at least $113\times$ smaller.
\textbf{Bottom.} \method{} makes video clips explorable in 4D.
Each example shows a novel view, with input inset at top left and additional views below.
}
\label{fig:teaser}
\vspace{3mm}
}]
\maketitle
{\let\thefootnote\relax\footnotetext{$^{*}$Work done during internship at Dolby Laboratories.}}
\begin{abstract}

We present \textbf{\method}, a feed-forward 4D Gaussian splatting method that converts an unposed casual video into a compact representation averaging 4.3~MB (16~Mbps).
Existing methods face a trade-off.
Per-scene optimization produces high-quality results but takes several minutes to hours,
while feed-forward methods are fast but produce large representations that are difficult to store and stream.
To bridge this gap, we encode a scene as a bitstream of triplanes, anchors, and MLPs.
We propose a tracked bounding box that aligns dynamic triplanes so standard video codecs can compress them efficiently.
The bitstream is decoded into Gaussians for interactive 4D playback on a phone.
To better evaluate 4D reconstruction, we introduce \textbf{Everyday4D}, a benchmark of videos with diverse camera and object motion.
Experiments show our method matches or exceeds state-of-the-art feed-forward reconstruction quality with representations at least $113\times$ smaller than the strongest baseline.
With test-time refinement, it achieves higher quality, smaller size, and faster optimization than all evaluated scene-specific baselines.
\end{abstract}

\vspace*{-12pt}{\let\thefootnote\relax\footnotetext{\method{} is named after Vamana, an avatar of Lord Vishnu in Hindu scriptures, who appears as a small boy yet grows to cover the universe. Similarly, our method compresses a large 4D scene into a small bitstream.}} %

\vspace{-2mm}
\section{Introduction}
\label{sec:intro}

A video captures a moment only from the viewpoints the camera recorded. 3D/4D reconstruction~\cite{kerbl20233d,gupta2026_genwildsplat} and world models~\cite{tahboub2026_worldtour} let users explore that moment from arbitrary viewpoints, supporting immersive playback and digital content creation~\cite{gupta2024_paintscene4d}. However, current 3D and 4D representations demand substantial storage, bandwidth, and computation, limiting their use on phones. Making \textit{4D video} as practical as ordinary 2D video would make these experiences more accessible.

\begin{table}[t]
\centering
\caption{\textbf{Limitations of existing methods.}
Reconstructing 4D scenes from everyday videos requires pose-free,
feed-forward methods with compact representations that adapt to available bandwidth.}
\label{tab:related}
\vspace{-3.5mm}

\begingroup
\setlength{\tabcolsep}{3pt}
\setlength{\aboverulesep}{0pt}
\setlength{\belowrulesep}{0pt}
\renewcommand{\arraystretch}{1.02}
\resizebox{\linewidth}{!}{%
\begin{tabular}{@{}llccccc@{}}
\toprule
\textbf{Category} & \textbf{Method}
& \makecell{\textbf{Monocular}\\\textbf{video}}
& \makecell{\textbf{Pose-}\\\textbf{free}}
& \makecell{\textbf{Feed-}\\\textbf{forward}}
& \textbf{Compressed}
& \makecell{\textbf{Variable}\\\textbf{bitrate}} \\
\midrule
\multirow{2}{*}{\shortstack[l]{Scene-\\specific}}
& 4DGS~\cite{wu2024_4dgs}\venue{CVPR'24}
& \yes & \no & \no & \no & \no \\
& MoSca~\cite{lei2025_mosca}\venue{CVPR'25}
& \yes & \yes & \no & \no & \no \\
\midrule
\multirow{3}{*}{\shortstack[l]{Feed-\\forward}}
& MoVieS~\cite{lin2026_movies}\venue{CVPR'26}
& \yes & \no & \yes & \no & \no \\
& NeoVerse~\cite{yang2026_neoverse}\venue{CVPR'26}
& \yes & \yes & \yes & \no & \no \\
& C4G~\cite{kim2026_c4g}\venue{arXiv'26}
& \yes & \yes & \yes & \yes & \no \\
\midrule
\multirow{3}{*}{\shortstack[l]{Compressed\\scene-specific}}
& TV-GS~\cite{kathariya2026_tvgs}\venue{ICNC'26}
& \no & \no & \no & \yes & \yes \\
& $\mathrm{V}^{3}$~\cite{wang2024v}\venue{SIGGRAPH Asia'24}
& \no & \no & \no & \yes & \yes \\
& MoDec-GS~\cite{kwak2025_modecgs}\venue{CVPR'25}
& \yes & \no & \no & \yes & \no \\
\midrule
\rowcolor{oursbg}
\textbf{Ours} & \textbf{\method{}}
& \yes & \yes & \yes & \yes & \yes \\
\bottomrule
\end{tabular}%
}
\endgroup
\vspace{0mm}
\end{table}

Existing 4D reconstruction methods trade off speed, quality, and storage (Tab.~\ref{tab:related}). Scene-specific methods~\cite{wu2024_4dgs, lei2025_mosca} reconstruct scenes accurately but require lengthy per-scene optimization. Feed-forward methods reconstruct dynamic scenes quickly from monocular videos. However, high-quality feed-forward methods~\cite{yang2026_neoverse, lin2026_movies} require hundreds to thousands of megabytes, while compact alternatives~\cite{xu2025_4dgt, kim2026_c4g} use tens of megabytes or less at lower quality. Among compact 4D methods~\cite{kathariya2026_tvgs,kwak2025_modecgs,zhang2025_mega}, TV-GS~\cite{kathariya2026_tvgs} encodes triplanes with standard video codecs but requires per-scene optimization and multi-camera rigs, limiting its use on casual videos.

Combining fast reconstruction with efficient storage and streaming therefore remains challenging for casual videos. To use video codecs efficiently, a model must map pixel-aligned features to spatially coherent planes and align moving content across frames to exploit temporal redundancy.

In this paper, we present \textbf{\method} (\underline{V}ideos \underline{A}s \underline{M}obile-stre\underline{A}mable, dy\underline{NA}mic 4D Gaussians), a method for reconstructing 4D scenes from casual videos. First, we separate moving objects from the background to keep static parts fixed in 3D under large camera motion. Next, we project features from a geometry backbone~\cite{wang2026pi} onto triplanes~\cite{zou2024_tgs}, whose regular 2D grids standard video codecs can compress~\cite{wu2024_tetrirf,kathariya2026_tvgs,lee2026coordinate}. Finally, a tracked, texel-snapped box aligns dynamic triplanes across frames to improve compression. The resulting bitstream averages 4.3~MB and supports interactive playback from novel views on a phone (Fig.~\ref{fig:teaser}).

Trained on over 100K clips, our model improves mean PSNR across datasets by 1.2~dB over the best baseline in both posed and pose-free settings, using about $1/774$ and $1/113$ of their respective storage.
With test-time refinement, our method surpasses all evaluated scene-specific baselines in quality, with smaller size (7~MB) and faster optimization (10 minutes). To test generalization under complex camera motion and scene dynamics, we also introduce \textbf{Everyday4D}.

\noindent Our contributions are:
\begin{itemize}
\item We reconstruct 4D scenes from video in one feed-forward pass for interactive phone playback, with optional test-time refinement to improve quality.
    \item We propose a segmentation pipeline guided by a vision-language model (VLM) that identifies moving objects under large camera motion.
    \item We align dynamic triplanes with a tracked, texel-snapped box for efficient video compression.
    \item We introduce \textbf{Everyday4D} to evaluate 4D reconstruction under diverse camera and object motion.
\end{itemize}

\begin{figure}[t]
  \centering
  \includegraphics[width=\columnwidth]{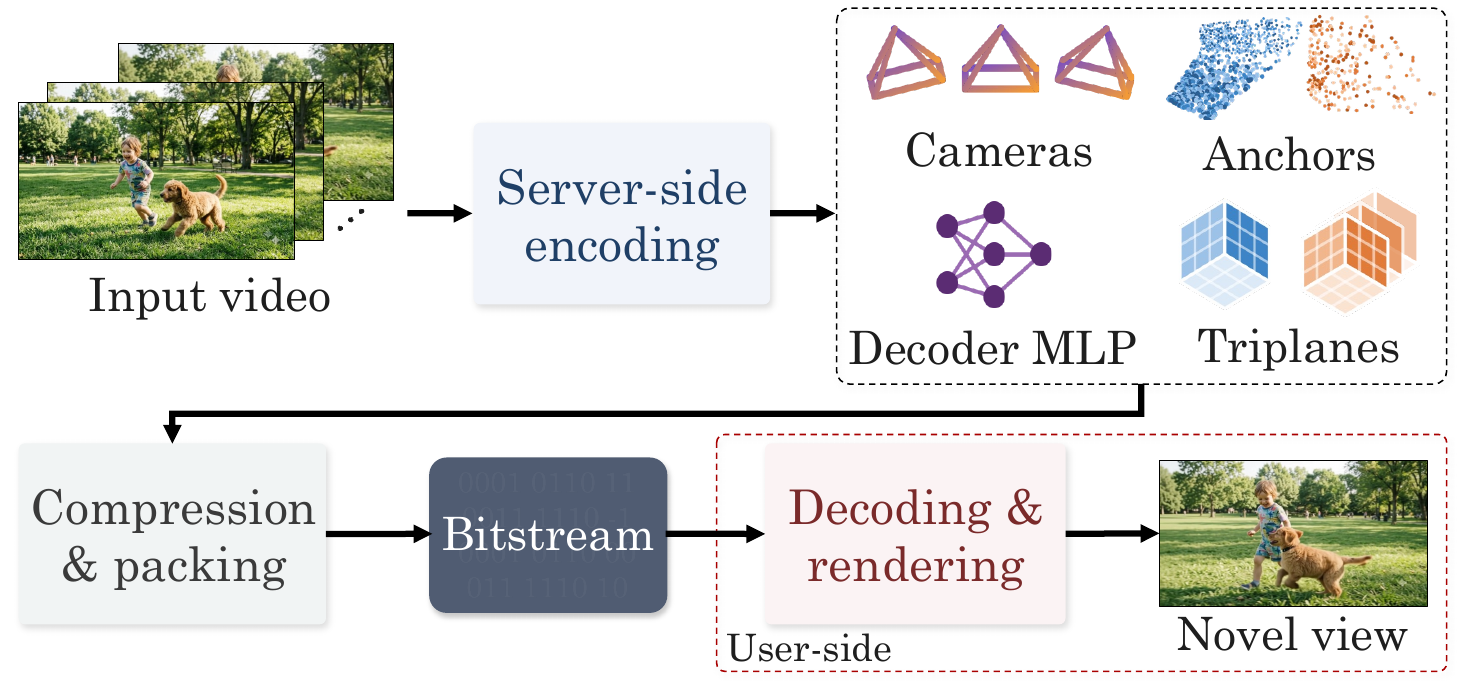}
  \vspace{-8.25mm}
  \caption{\textbf{Pipeline overview.} \method encodes a video into triplanes, anchors, and decoder MLPs. We compress these and pack them into a bitstream that a phone decodes and renders.
}
  \vspace{-2.25mm}

  \label{fig:overview}
\end{figure}

\begin{pinnedfloat}{3}{full}
\begin{figure*}
    \centering
    \includegraphics[width=\linewidth]{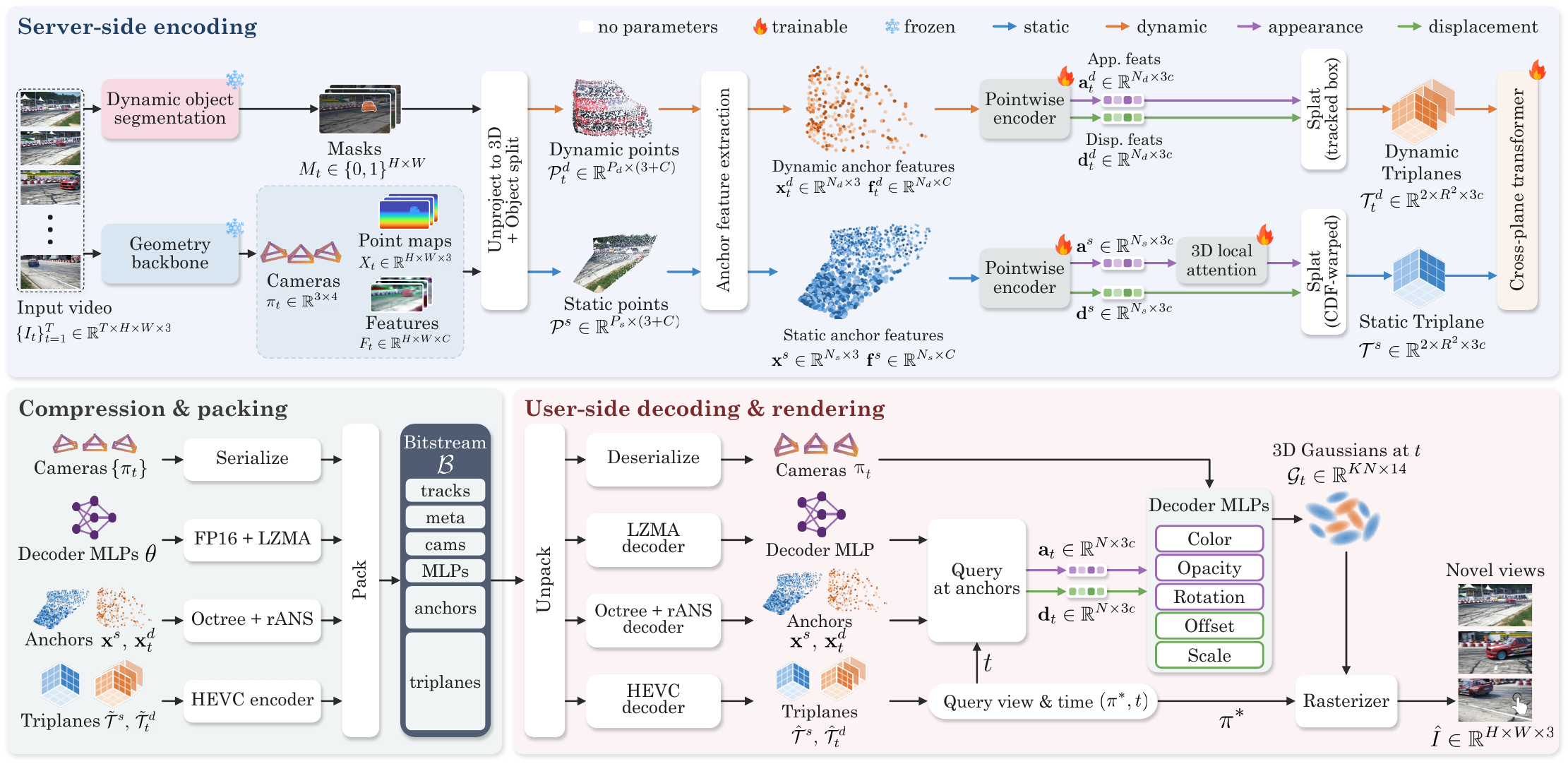}
    \\\vspace{-3mm}
\caption{
\textbf{Overview of \method.}
\textbf{Server-side encoding.} A geometry backbone estimates cameras $\pi_t$ for an unposed monocular video $\mathcal{I}=\{I_t\}_{t=1}^{T}$ and lifts image features to 3D. Dynamic masks $M_t$ let us represent the background once with shared anchors $\mathbf{x}^{s}$ and preserve motion with per-frame anchors $\mathbf{x}_t^{d}$. A shared pointwise encoder reduces feature width before attention and separates appearance (color, opacity, and rotation) from displacement (offsets and scales). Local 3D attention pools nearby observations to refine background appearance. The CDF warp~\cite{lee2026coordinate} allocates more resolution to dense static regions. Tracked boxes align dynamic features across frames for compression. The cross-plane transformer gives sparsely observed regions global context by mixing tokens across three planes.
\textbf{Compression \& packing.} We pack compressed triplanes, anchors, decoder MLPs, cameras, metadata, and 2D tracks into a compact bitstream $\mathcal{B}$ for transmission.
\textbf{User-side decoding and rendering.} At time $t$, the phone decompresses $\mathcal{B}$, bilinearly samples triplane features at the recovered anchors, and decodes Gaussians with lightweight MLPs. It rasterizes static and dynamic Gaussians together from the target view.
}

    \label{fig:method}
        \vspace{-5pt}

\end{figure*}
\end{pinnedfloat}

\begin{pinnedfloat}{4}{full}
\begin{figure*}
    \centering
    \includegraphics[width=\linewidth, trim={0mm 0mm 0mm 0mm}, clip]{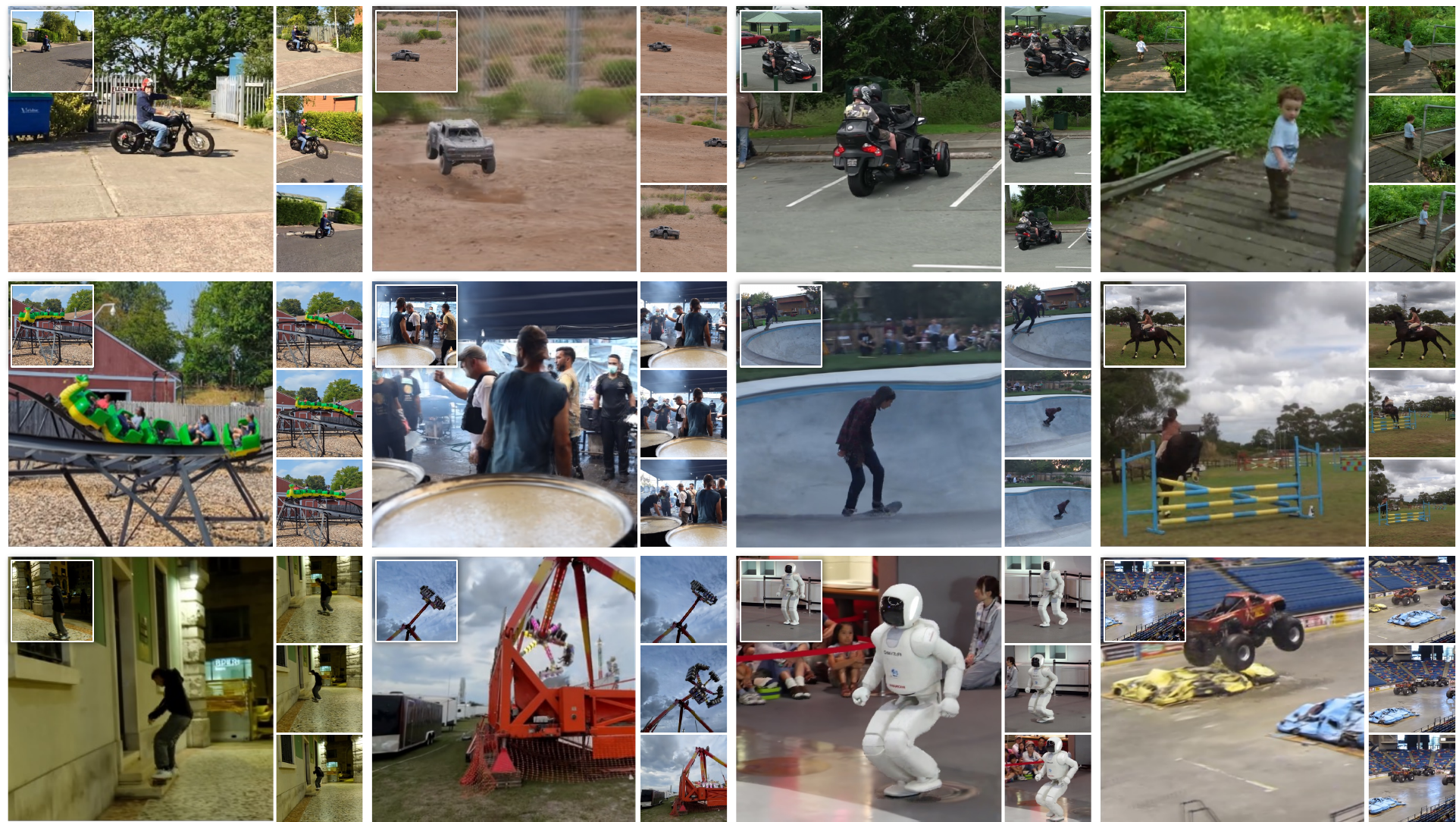}
    \\\vspace{-5pt}
    \caption{\textbf{Gallery of results.} We evaluate \method on Everyday4D, covering large camera motion, diverse environments and dynamics, and multiple moving subjects common in everyday videos. Each scene shows an input frame (top-left inset) and four held-out-view renders.}
    \label{fig:gallery}
        \vspace{-2mm}

\end{figure*}
\end{pinnedfloat}

\begin{pinnedfloat}{5}{full}
\begin{table*}[t]\vfuzz=2pt %
    \centering
    \caption{\textbf{Quantitative comparison with feed-forward baselines.}
    We report our results at QP27. C4G takes unposed input but does not output source cameras. We therefore evaluate it only in the posed setting. Colors mark \capbest{best} and \capsecond{second-best}
    results within each pose setting.}
    \label{tab:feedforward_comparison}
    \vspace{-3mm}
    \setlength{\tabcolsep}{3pt}
    \renewcommand{\arraystretch}{1.0}
    \resizebox{\textwidth}{!}{%
    \begin{tabular}{@{}c l ccc ccc ccc ccc c@{}}
        \toprule
        & & \multicolumn{3}{c}{DyCheck~\cite{gao2022monocular}}
        & \multicolumn{3}{c}{NVIDIA~\cite{yoon2020novel}}
        & \multicolumn{3}{c}{TUM~\cite{sturm2012benchmark}}
        & \multicolumn{3}{c}{Everyday4D}
        & \\
        \cmidrule(lr){3-5}
        \cmidrule(lr){6-8}
        \cmidrule(lr){9-11}
        \cmidrule(lr){12-14}
        & Method
        & PSNR $\uparrow$ & SSIM $\uparrow$ & LPIPS $\downarrow$
        & PSNR $\uparrow$ & SSIM $\uparrow$ & LPIPS $\downarrow$
        & PSNR $\uparrow$ & SSIM $\uparrow$ & LPIPS $\downarrow$
        & PSNR $\uparrow$ & SSIM $\uparrow$ & LPIPS $\downarrow$
        & Size (MB) $\downarrow$ \\
        \midrule

        \multirow{4}{*}{\rotatebox[origin=c]{90}{\textit{Posed}}}
        & 4DGT~\cite{xu2025_4dgt}
        & 13.47 & 0.385 & 0.339
        & \second{20.32} & 0.543 & 0.291
        & 18.37 & 0.601 & 0.339
        & 18.00 & 0.579 & 0.417
        & 21.8 \\

        & MoVieS~\cite{lin2026_movies}
        & \second{15.48} & \second{0.425} & \second{0.251}
        & 20.07 & \second{0.572} & \second{0.163}
        & \second{20.09} & \second{0.690} & \second{0.202}
        & \second{21.16} & \second{0.712} & \second{0.210}
        & 3,133 \\

        & C4G~\cite{kim2026_c4g}
        & 13.06 & 0.392 & 0.421
        & 17.04 & 0.438 & 0.477
        & 18.61 & 0.569 & 0.405
        & 17.76 & 0.565 & 0.540
        & \best{2.76} \\

        & \textbf{\method{} (Ours)}
        & \best{15.67} & \best{0.435} & \best{0.244}
        & \best{21.34} & \best{0.652} & \best{0.158}
        & \best{20.74} & \best{0.724} & \best{0.192}
        & \best{24.09} & \best{0.784} & \best{0.199}
        & \second{4.05} \\
        \midrule
        \multirow{3}{*}{\rotatebox[origin=c]{90}{\textit{Pose-free}}}
        & NeoVerse~\cite{yang2026_neoverse}
        & \second{15.82} & 0.400 & \second{0.267}
        & \second{18.46} & 0.420 & \second{0.241}
        & \second{23.30} & \second{0.774} & \second{0.156}
        & 18.74 & 0.574 & 0.297
        & \second{200} \\

        & FL4N~\cite{hong2026fl4n}
        & \best{16.64} & \best{0.481} & 0.294
        & 17.42 & \second{0.484} & 0.589
        & 22.08 & 0.736 & 0.158
        & \second{21.56} & \second{0.676} & \second{0.239}
        & 520 \\

        & \textbf{\method{} (Ours)}
        & 15.29 & \second{0.406} & \best{0.258}
        & \best{20.53} & \best{0.533} & \best{0.185}
        & \best{24.21} & \best{0.832} & \best{0.143}
        & \best{22.33} & \best{0.703} & \best{0.220}
        & \best{4.58} \\
        \bottomrule
    \end{tabular}%
    }
\end{table*}
\end{pinnedfloat}

\begin{pinnedfloat}{5}{full}
\begin{figure*}
    \centering
        \qualfigure{941}{550}{26}{29}{\includegraphics[width=915\unitlength]{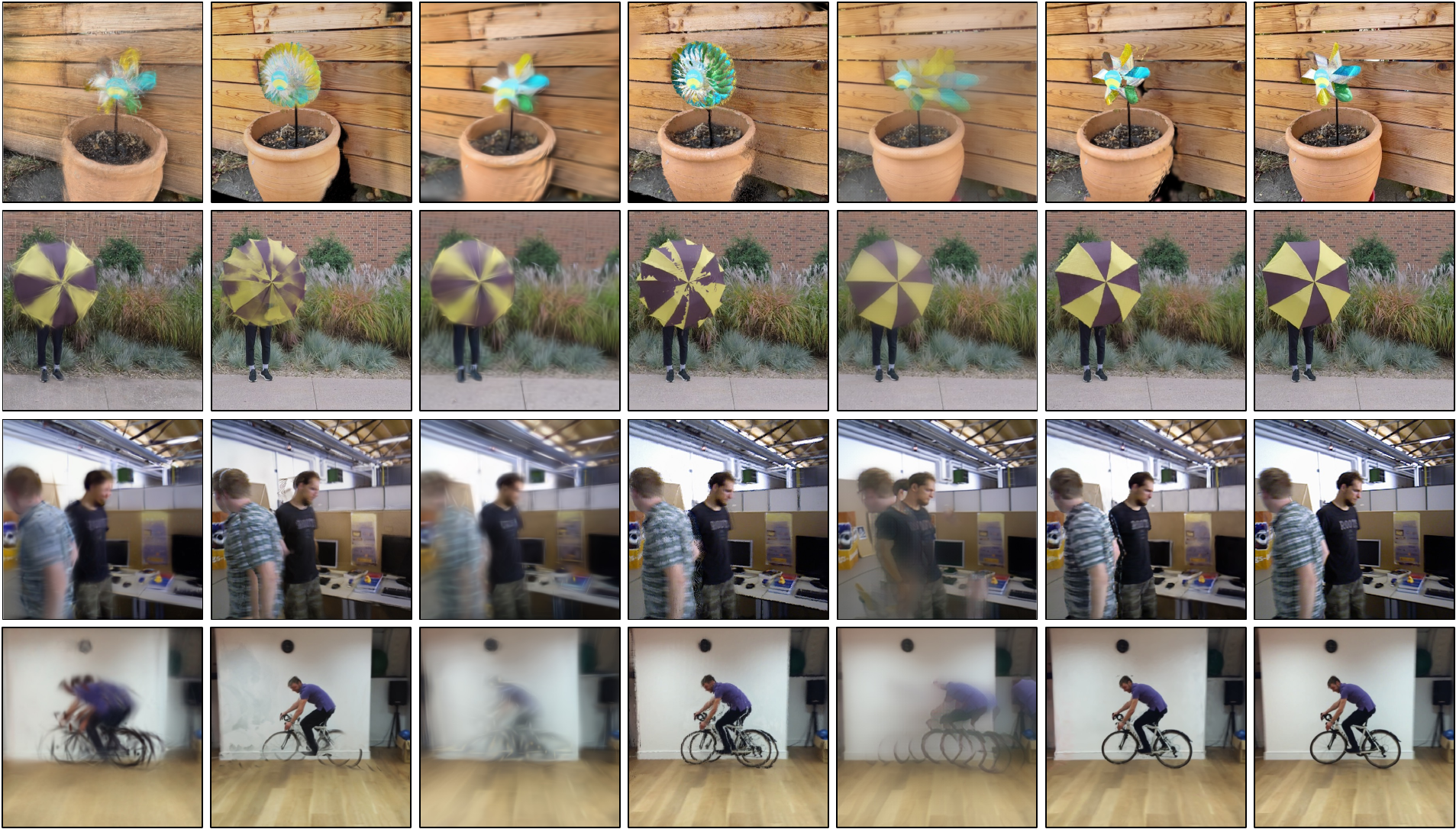}}{%
      \qlcol{91.4}{13.9}{4DGT~\cite{xu2025_4dgt}}\qlcol{222.1}{13.9}{MoVieS~\cite{lin2026_movies}}%
      \qlcol{352.8}{13.9}{C4G~\cite{kim2026_c4g}}\qlcol{483.5}{13.9}{NeoVerse~\cite{yang2026_neoverse}}%
      \qlcol{614.2}{13.9}{FL4N~\cite{hong2026fl4n}}\qlcol{744.9}{13.9}{\method{} (Ours)}\qlcol{875.6}{13.9}{Ground Truth}%
      \qlrow{21.2}{484.9}{DyCheck~\cite{gao2022monocular}}\qlrow{21.2}{354.6}{NVIDIA~\cite{yoon2020novel}}%
      \qlrow{21.2}{224.4}{TUM~\cite{sturm2012benchmark}}\qlrow{21.2}{94.1}{Everyday4D}}
    \vspace{-8mm}
    \caption{
\textbf{Qualitative comparison with feed-forward methods.}
For a fair comparison, we evaluate all methods in the posed setting using the same dataset cameras. Baselines blur or duplicate pinwheel blades (row~1), distort umbrella patterns (row~2), produce ghosting around people (row~3), and show overlapping bicycle wheels (row~4). Our method better preserves subject shapes and background details.
}
    \label{fig:ffresults}
        \vspace{-2mm}

\end{figure*}
\end{pinnedfloat}

\begin{pinnedfloat}{6}{full}
\begin{table*}[t]
    \centering
\caption{\textbf{Comparison with scene-specific baselines.}
All methods use the posed-setting cameras, and we report our results at QP22. We measure preprocessing and optimization time in minutes, including segmentation and the feed-forward pass for our method.
}

    \vspace{-3mm}
    \label{tab:ttr_comparison}
    \setlength{\tabcolsep}{2.5pt}
    \renewcommand{\arraystretch}{1.0}
    \resizebox{\textwidth}{!}{%
    \begin{tabular}{@{}l c ccc ccc ccc ccc c@{}}
        \toprule
        & & \multicolumn{3}{c}{DyCheck~\cite{gao2022monocular}}
        & \multicolumn{3}{c}{NVIDIA~\cite{yoon2020novel}}
        & \multicolumn{3}{c}{TUM~\cite{sturm2012benchmark}}
        & \multicolumn{3}{c}{Everyday4D}
        & \\
        \cmidrule(lr){3-5}
        \cmidrule(lr){6-8}
        \cmidrule(lr){9-11}
        \cmidrule(lr){12-14}
        Method
        & Time $\downarrow$
        & PSNR $\uparrow$ & SSIM $\uparrow$ & LPIPS $\downarrow$
        & PSNR $\uparrow$ & SSIM $\uparrow$ & LPIPS $\downarrow$
        & PSNR $\uparrow$ & SSIM $\uparrow$ & LPIPS $\downarrow$
        & PSNR $\uparrow$ & SSIM $\uparrow$ & LPIPS $\downarrow$
        & Size (MB) $\downarrow$ \\
        \midrule

        4DGS~\cite{wu2024_4dgs}
        & 116.2
        & 13.58 & 0.321 & 0.361
        & 16.72 & 0.349 & 0.439
        & \second{22.50} & \second{0.758} & 0.143
        & 23.94 & 0.833 & 0.146
        & 27 \\

        SoM~\cite{wang2025_shape}
        & \second{15.0}
        & 14.90 & 0.389 & 0.269
        & 21.44 & 0.625 & 0.146
        & 21.66 & 0.742 & 0.200
        & 23.90 & 0.835 & 0.189
        & 9.5 \\

        SE3BSGS~\cite{zhang2026_se3spline}
        & 162.0
        & 15.76 & 0.392 & 0.244
        & 21.71 & 0.650 & 0.155
        & 21.91 & 0.734 & 0.158
        & 24.95 & 0.860 & 0.130
        & 47 \\

        USplat4D~\cite{guo2026_usplat4d}
        & 120.2
        & 15.64 & 0.386 & 0.253
        & 21.92 & 0.659 & 0.135
        & 22.03 & 0.734 & 0.144
        & 24.77 & 0.840 & 0.126
        & 74 \\

        MoSca~\cite{lei2025_mosca}
        & 66.9
        & 15.72 & 0.392 & \second{0.236}
        & 22.24 & 0.671 & \second{0.133}
        & 22.03 & 0.739 & 0.142
        & 25.23 & 0.856 & \second{0.110}
        & 57 \\

        MoDec-GS~\cite{kwak2025_modecgs}
        & 28.6
        & 12.88 & 0.316 & 0.405
        & 17.75 & 0.421 & 0.348
        & 18.78 & 0.706 & 0.204
        & 24.33 & \second{0.863} & 0.142
        & \second{7.4} \\

        WorldTree~\cite{wang2026_worldtree}
        & 76.0
        & \second{15.78} & \second{0.395} & 0.253
        & \second{22.26} & \second{0.675} & 0.135
        & 22.20 & 0.742 & \second{0.139}
        & \second{25.26} & 0.856 & 0.116
        & 109 \\

        \midrule
        \textbf{\method (w/ TTR)}
        & \best{9.8}
        & \best{16.15} & \best{0.429} & \best{0.217}
        & \best{22.48} & \best{0.709} & \best{0.118}
        & \best{23.08} & \best{0.780} & \best{0.138}
        & \best{26.65} & \best{0.890} & \best{0.100}
        & \best{6.7} \\

        \bottomrule
    \end{tabular}%
    }
\end{table*}
\end{pinnedfloat}

\begin{pinnedfloat}{6}{full}
\begin{figure*}
    \centering
        \qualfigure{942}{554}{28}{32}{\includegraphics[width=914\unitlength]{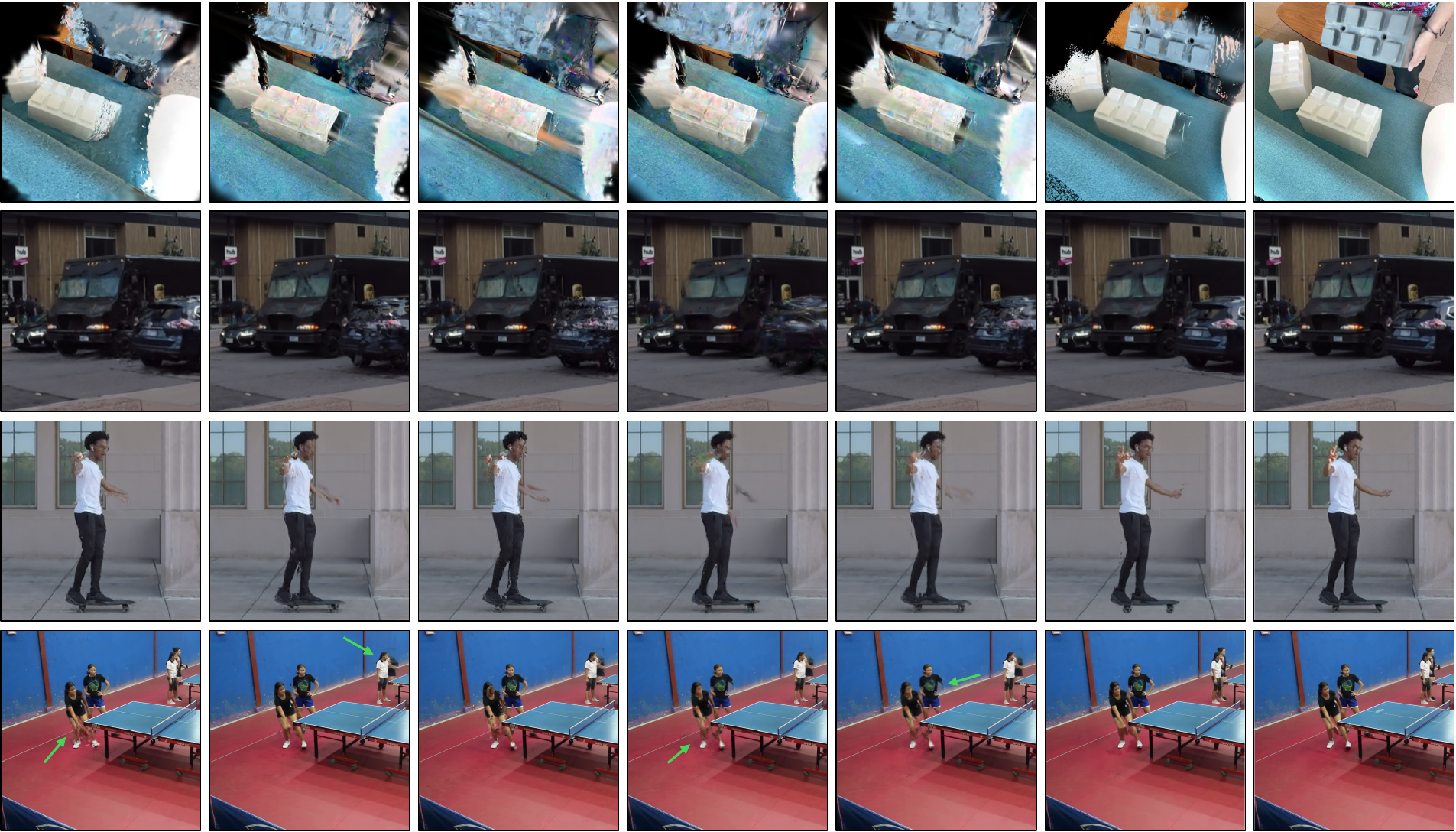}}{%
      \qlcol{93.3}{14.2}{SoM~\cite{wang2025_shape}}\qlcol{223.9}{14.2}{MoSca~\cite{lei2025_mosca}}%
      \qlcol{354.4}{14.2}{USplat4D~\cite{guo2026_usplat4d}}\qlcol{485.0}{14.2}{SE3BSGS~\cite{zhang2026_se3spline}}%
      \qlcol{615.6}{14.2}{WorldTree~\cite{wang2026_worldtree}}\qlcol{746.1}{14.2}{\method{} (Ours)}\qlcol{876.7}{14.2}{Ground Truth}%
      \qlrow{21.7}{488.75}{DyCheck~\cite{gao2022monocular}}\qlrow{21.7}{358.25}{NVIDIA~\cite{yoon2020novel}}%
      \qlrow{21.7}{227.75}{NVIDIA~\cite{yoon2020novel}}\qlrow{21.7}{97.25}{Everyday4D}}
    \vspace{-8mm}
    \caption{
\textbf{Qualitative comparison with scene-specific methods.}
With test-time refinement, our method recovers clearer block geometry on DyCheck (row~1), cleaner vehicle boundaries in Truck (row~2), and a sharper skater pose and table-tennis players' hands (rows~3 and~4, respectively). Competing methods show surface noise and duplicated geometry after per-scene optimization.
}
    \label{fig:ssresults}
        \vspace{-5pt}

\end{figure*}
\end{pinnedfloat}

\begin{pinnedfloat}{7}{left}
\begin{figure}[t]
  \centering
  \includegraphics[width=\columnwidth]{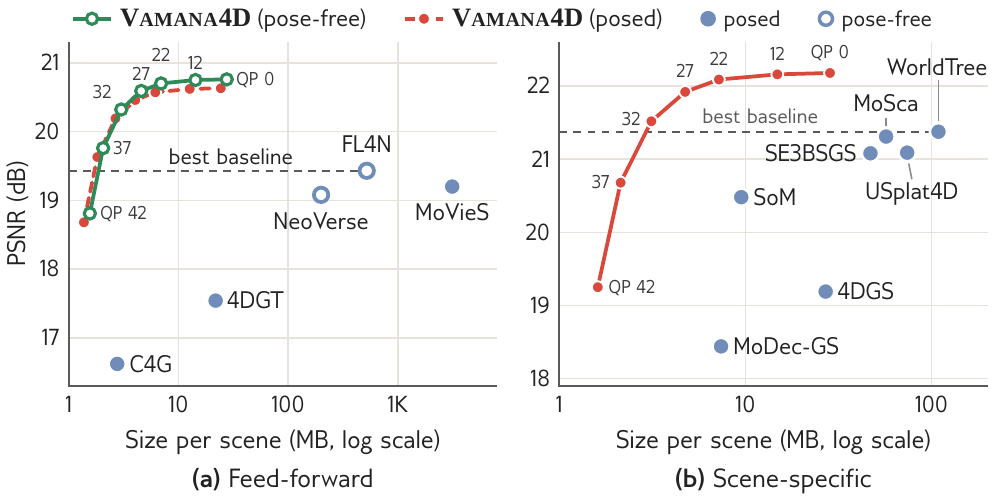}
  \vspace{-7mm}
  \caption{\textbf{Rate--distortion comparison.}
PSNR versus size per scene for (a)~feed-forward and (b)~scene-specific reconstruction.
}
  \vspace{-3mm}

  \label{fig:rd}
\end{figure}
\end{pinnedfloat}

\begin{pinnedfloat}{7}{right}
\begin{figure}[t]
  \centering

  \includegraphics[width=\columnwidth]{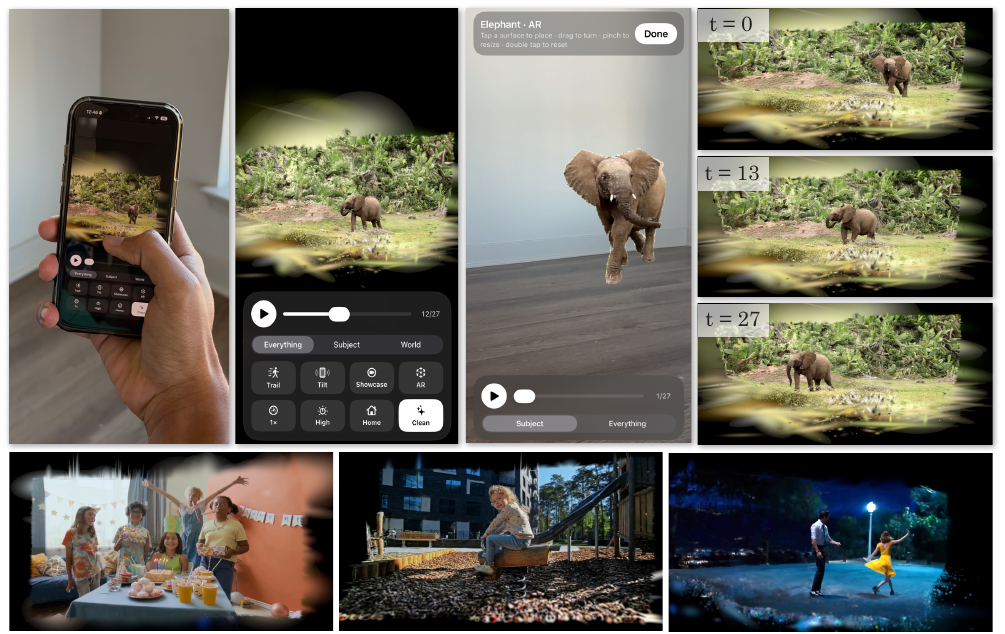}
  \vspace{-7mm}
\caption{\textbf{Mobile playback.} \textbf{Top.} Our app plays reconstructed 4D scenes on a phone and lets users place moving subjects in their surroundings through AR. \textbf{Bottom.} The app plays diverse video clips as interactive 4D scenes.}
  \vspace{-1mm}

  \label{fig:applications}
\end{figure}
\end{pinnedfloat}

\begin{pinnedfloat}{7}{right}
\begin{figure}[t]
  \centering
  \includegraphics[width=\columnwidth]{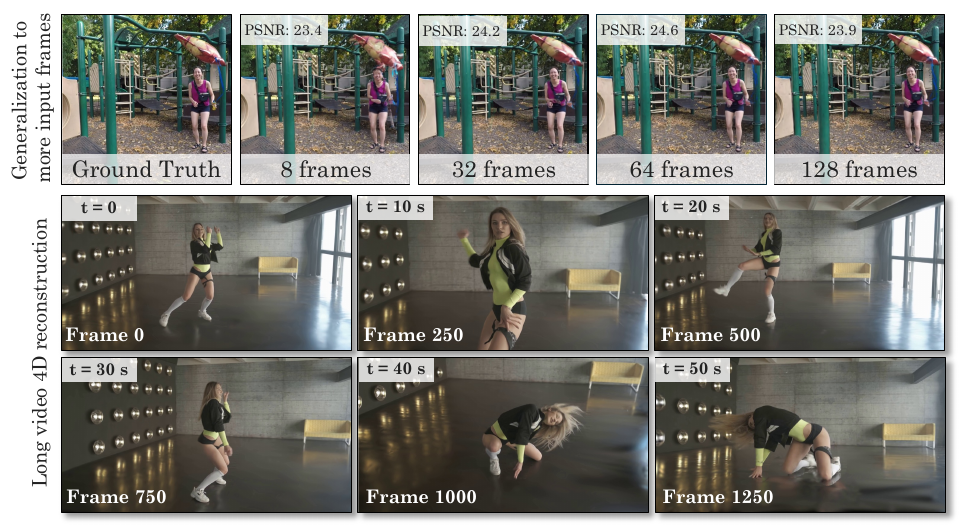}
  \vspace{-7mm}
  \caption{\textbf{Long-video 4D recon.}
\textbf{Top.} With Pi3X, our method generalizes to 128 input frames.
\textbf{Bottom.} Our streaming variant, built on~\cite{chen2026lingbotmap}, reconstructs a scene spanning over 1,250 frames.}
  \vspace{-2mm}

  \label{fig:longvideo}
\end{figure}
\end{pinnedfloat}

\begin{pinnedfloat}{8}{left}
\begin{table}[t]
    \centering
    \caption{\textbf{Ablation studies.}
    We average results across all datasets in the posed setting.    \emph{w/o stat.-dyn.} uses per-frame triplanes for all content, and \emph{w/o dyn. masks} retains only the static triplane.}
    \label{tab:ablations}
    \vspace{-2mm}
    \scriptsize
    \setlength{\tabcolsep}{1.5pt}
    \renewcommand{\arraystretch}{1.0}

    \begin{adjustbox}{max width=\columnwidth}
        \begin{tabular}[t]{@{}lrrr@{}}
            \multicolumn{4}{@{}c@{}}{\textbf{Reconstruction (Uncompressed)}}\\[2pt]
            \toprule
            Variant & PSNR & SSIM & LPIPS \\
            \midrule
            w/o stat.-dyn.  & 18.89 & 0.581 & 0.269 \\
            w/o pointwise    & 19.37 & 0.590 & 0.321 \\
            w/o 3D attn.     & 19.66 & 0.585 & 0.293 \\
            w/o cross-plane  & 19.40 & 0.579 & 0.308 \\
            w/o CDF warp         & 19.53 & 0.595 & 0.286 \\
            \midrule
            \textbf{Full model} & \textbf{19.84} & \textbf{0.602} & \textbf{0.264} \\
            \bottomrule
        \end{tabular}\hspace{5pt}%
        \begin{tabular}[t]{@{}lrr@{}}
            \multicolumn{3}{@{}c@{}}{\textbf{Compression (QP22)}}\\[2pt]
            \toprule
            Variant & MB & PSNR \\
            \midrule
            Fixed box         & \textbf{4.17} & 17.75 \\
            Per-frame box     & 5.84 & 19.50 \\
            w/o temp. cons.   & 5.28 & 19.45 \\
            \midrule
            \textbf{Tracked box} & 4.62 & \textbf{19.52} \\
            \bottomrule
        \end{tabular}\hspace{5pt}%
        \begin{tabular}[t]{@{}lr@{}}
    \multicolumn{2}{@{}c@{}}{%
    \shortstack{\textbf{Dynamic masks}}%
}\\[2pt]
    \toprule
    Variant & Dyn. PSNR \\
    \midrule
    w/o VLM proposals & 24.00 \\
    w/o shadows       & 24.72 \\
    Dilate masks (8~px)     & 24.33 \\
    Erode masks (8~px)      & 20.34 \\
    w/o dyn. masks         & 16.41 \\
    \midrule
    \textbf{Full model} & \textbf{24.87} \\
    \bottomrule
\end{tabular}
    \end{adjustbox}
    \vspace{-2mm}
\end{table}
\end{pinnedfloat}

\vspace{-1mm}
\section{Related Work}
\vspace{-0.5mm}
\textbf{Scene-specific 4D Gaussian splatting} methods optimize a Gaussian representation for each video. They model motion using deformation fields~\cite{wu2024_4dgs,yang2024_deformable,bae2024_pgemb,xu2024_grid4d}, space-time primitives~\cite{yang2024_native4dgs,li2024_stg,duan2024_4drotor}, Gaussian trajectories~\cite{lin2024_gaussianflow,park2025_splinegs,morkva2026_mosaicgs,zhang2026_se3spline}, motion scaffolds~\cite{huang2024_scgs,wang2025_shape,lei2025_mosca,liang2025_himor}, or hierarchical and multi-scale motion~\cite{wang2026_worldtree,li2026_msdynamics}. Others add regularizers for casual videos~\cite{stearns2024_marbles,liu2025_modgs,wu2025_origs,guo2026_usplat4d}. Although accurate, these methods require long per-scene optimization and are not compact. In contrast, with test-time refinement, \method{} optimizes a scene in under 10 minutes and compresses it to about 7~MB.

\noindent \textbf{Feed-forward 4D Gaussian splatting} methods learn shared video priors for reconstruction without per-scene optimization, like generalizable radiance fields~\cite{gupta2024_gsn,gupta2024_gaura,madavan2025_ganesh}. They predict time-conditioned Gaussians~\cite{ren2024_l4gm,liang2025_btimer,shen2025_nutworld} or motion~\cite{lin2025_dgslrm,lin2026_movies} from monocular video, or use Gaussian transformers~\cite{yang2025_storm,xu2025_4dgt} across views and time. Recent work supports unposed inputs~\cite{yang2026_neoverse}, online reconstruction~\cite{wu2025_streamsplat,xian2026_dynstream}, and compact scene states~\cite{kim2026_c4g,yang2026_sparc4d}. However, most still produce large representations that hinder storage and streaming. In contrast, our method reconstructs a 4D scene in a feed-forward pass and compresses it to about 4.3~MB.

\noindent \textbf{Compressed 3D/4D Gaussian splatting.}
Static Gaussian compression uses pruning~\cite{fan2024_lightgaussian,lee2024_compact3dgs,fang2024_minisplatting}, quantization~\cite{niedermayr2024_compressed3dgs,xie2024_mesongs,navaneet2024_compgs}, entropy models~\cite{chen2024_hac,wang2024_contextgs,chen2025_fcgs}, and codec-friendly planes~\cite{morgenstern2024_sog,lee2025_featureplanes}. Dynamic methods exploit temporal redundancy through compact motion models~\cite{katsumata2024_compactdynamic,sun2024_3dgstream,kwak2025_modecgs,park2026_cc4dgs}, compact primitives~\cite{zhang2025_mega,lee2025_omg4}, anchors and point-based latents~\cite{huang2025_adcgs,ma2026_hpc}, feature streams~\cite{wang2024_videorf,li2025_gifstream,kathariya2026_tvgs,wu2024_tetrirf}, rate--distortion optimization~\cite{hu2025_4dgc,liu2025_light4gs}, and residual coding~\cite{wang2023_rerf,nguyen2026_quarcgs}. Most require per-scene optimization or posed multi-view input. TC-GS~\cite{wang2025tc} targets static scenes, and $\mathrm{V}^{3}$~\cite{wang2024v}, SAGA~\cite{gao2026gaussian}, and D-FCGS~\cite{zhang2026d} rely on posed multi-view input in their design or evaluation. This limits direct comparison with \method{}, which reconstructs 4D scenes from unposed monocular video and applies standard video compression.
\vspace{-0.5mm}
\section{Method}

\subsection{Problem Formulation and Overview}

Given an unposed monocular video $\mathcal{I}=\{I_t\}_{t=1}^{T}$, we predict a compact 4D representation $\mathcal{Z}=f_{\phi}(\mathcal{I})$ in a feed-forward pass and encode it as a bitstream $\mathcal{B}=\operatorname{Enc}(\mathcal{Z})$ (Fig.~\ref{fig:overview}). We represent the static background once and moving regions per frame (Sec.~\ref{sec:disentanglement}).
We aggregate geometry backbone features at anchors, project them onto triplanes using static and dynamic mappings, and apply a cross-plane transformer (Sec.~\ref{sec:projection}).
At playback, the phone decompresses $\mathcal{B}$, recovers Gaussians with MLPs $D_{\theta}$, and rasterizes them from a target camera $\pi^{*}$ at source time $t$ (Sec.~\ref{sec:transmission}).
For novel-time evaluation, we interpolate dynamic Gaussians using source-frame tracks (Sec.~\ref{sec:intermediate}). During training, rendered images supervise $f_{\phi}$ and $D_{\theta}$ (Sec.~\ref{sec:training}). Fig.~\ref{fig:method} shows the full pipeline.

\subsection{Static-Dynamic Decomposition}
\label{sec:disentanglement}
We separate static and dynamic content so the background stays complete under new viewpoints.
Methods such as NeoVerse~\cite{yang2026_neoverse} predict per-pixel Gaussians with velocities for each frame.
Such methods can produce accurate input views, but new viewpoints may reveal holes where the background is seen only in other frames.
We therefore pool background observations across all frames into one shared static background and keep dynamic content per frame.

Our dynamic segmentation pipeline predicts binary masks $M_t$. First, a VLM~\cite{bai2025qwen3vl} lists candidate objects, including carried objects.
A segmentation model then tracks each object's pixel mask across the video.
Finally, we evaluate each track with semantic judgments, 3D consistency, predicted motion, and camera-compensated optical flow to separate object motion from camera motion.
Geometric and photometric checks identify shadows cast by moving objects.

We use $M_t$ to split lifted 3D points $\mathbf{X}_t$ into static and dynamic sets. We select $N_s$ shared static anchors $\mathbf{x}^{s}\in\mathbb{R}^{N_s\times3}$ to cover the background. For each frame, we sample $N_d$ dynamic anchors $\mathbf{x}_t^{d}\in\mathbb{R}^{N_d\times3}$ across the image's moving regions. Each anchor pools confidence-weighted features from nearby lifted points across frames (static) or within frames (dynamic), giving features $\mathbf{f}^{s}$ and $\mathbf{f}_t^{d}$.

\subsection{Feature Aggregation and Projection}
\label{sec:projection}
Geometry backbones~\cite{wang2024_dust3r,zhang2025_monst3r,wang2025_vggt,wang2025_cut3r,wang2026pi} learn features for per-pixel geometry, not for triplanes. We therefore aggregate features hierarchically before projection.
First, a pointwise encoder independently fuses each anchor's feature channels through displacement and appearance branches. Second, local 3D attention adds spatial context to static anchors using nearest neighbors. Each anchor aggregates neighboring features by similarity to build a consistent local representation.

\noindent\textbf{Triplane representation.}
After aggregation, static and dynamic features remain on irregular 3D anchors. Storing one feature vector per anchor becomes costly as anchor and frame counts grow, and the irregular layout prevents direct use of standard video codecs.
We adopt TV-GS triplanes~\cite{kathariya2026_tvgs} to store features on three orthogonal 2D grids~\cite{fridovichkeil2023_kplanes,cao2023_hexplane}.
Each triplane has an appearance part $\mathcal{T}_{\mathrm{app}}$ and a displacement part $\mathcal{T}_{\mathrm{disp}}$. Superscripts $s$ and $d$ mark static and dynamic, and we omit them when a statement holds for both. An anchor at normalized position $\hat{\mathbf{x}}_i$ bilinearly samples each part at its projection on each plane. Concatenating samples gives appearance and displacement features $\mathbf{a}_i=S(\mathcal{T}_{\mathrm{app}},\hat{\mathbf{x}}_i)$ and $\mathbf{d}_i=S(\mathcal{T}_{\mathrm{disp}},\hat{\mathbf{x}}_i)$. Regular grids let nearby anchors share features and support standard video compression (Sec.~\ref{sec:transmission}).

TV-GS optimizes triplanes per scene. In contrast, we construct separate static and dynamic triplanes in one forward pass by projecting predicted anchor features onto the planes. Direct projection causes static anchors to crowd into the same texels and moving objects to shift across dynamic planes over time. We therefore redistribute static anchors across the planes and project dynamic anchors within a tracked, texel-snapped box to improve compression.

\noindent\textbf{Static projection.} Static anchors form a shared triplane $\mathcal{T}^{s}$. Along each axis $r\in\{x,y,z\}$, we normalize anchor coordinates to the scene bounds $[x_r^{\min},x_r^{\max}]$ and apply an empirical cumulative distribution function (CDF) $F_r$, stored as a lookup table, giving static plane coordinates $u_{i,r}^{s}=F_r\big((x_{i,r}-x_r^{\min})/(x_r^{\max}-x_r^{\min})\big)$. This CDF warp allocates more plane resolution to densely occupied regions~\cite{lee2026coordinate}.

\noindent\textbf{Dynamic projection.} Dynamic anchors form per-frame triplanes $\mathcal{T}_t^d$ in bounding-box coordinates.
Tight per-frame boxes preserve detail, but frame-to-frame changes in position and size shift projected features and hurt compression.
A fixed sequence-wide box stabilizes coordinates but wastes resolution.
We therefore track a box with a smoothed center and stabilized extent, snap its center to the nearest texel along each axis $r\in\{x,y,z\}$ to remove sub-texel shifts between frames, and normalize anchor coordinates within the box.
\begin{equation}\label{eq:tracked_box}
    \scalebox{0.94}{$\displaystyle
        \tilde{c}_{t,r}
        = \delta_{t,r}\operatorname{round}\!\left(\frac{c_{t,r}}{\delta_{t,r}}\right),
        \quad
        u_{i,t,r}^{d}
        = \frac{x_{i,t,r}-\tilde{c}_{t,r}}{2h_{t,r}}+\frac{1}{2}.
    $}
\end{equation}
Along axis $r$, $h_{t,r}$ is the padded 5-frame running maximum of the distance from the smoothed center $c_{t,r}$ to the farthest subject-box corner. With $h_{t,r}$ fixed, snapping moves the box in whole texels of size $\delta_{t,r}=2h_{t,r}/R$ at resolution $R$. Each anchor contributes features to neighboring texels using bilinear weights scaled by the geometry backbone's confidence. The cross-plane transformer refines displacement and appearance triplanes formed by per-texel weighted averages.

\noindent\textbf{Cross-plane transformer.}
Anchor projection leaves gaps in triplanes that can degrade novel-time rendering. To extend local context, a cross-plane transformer connects distant regions across all three planes.
For each appearance or displacement part $\mathcal{T}_{b}=\{\mathcal{T}_{b,p}\}_{p\in\{xy,yz,xz\}}$, $b\in\{\mathrm{app},\mathrm{disp}\}$, we embed $16\times16$ patches from each plane as tokens,
\begin{equation}
    \mathbf{Z}_{b}
    = \operatorname{Concat}_{p}
    \left[E(\mathcal{T}_{b,p})+\mathbf{P}+\mathbf{e}_{b,p}\right],
\end{equation}
where $E$ embeds patches, $\mathbf{P}$ encodes 2D positions, and $\mathbf{e}_{b,p}$ identifies the plane and feature type. The transformer $\mathcal{H}$ lets each patch attend to 3072 tokens from three $512\times512$ planes. We add its projected output as a residual, $\bar{\mathcal{T}}_{b}=\mathcal{T}_{b}+\mathcal{H}(\mathbf{Z}_{b})$, and the same weights process displacement and appearance separately for the static triplane and each dynamic triplane.

\subsection{Bitstream Coding and Gaussian Decoding}
\label{sec:transmission}

We encode four triplane streams (static and dynamic displacement and appearance), static and dynamic anchors, decoder MLPs $\theta$, cameras $\mathcal{C}=\{\pi_t\}$, metadata $\mathcal{M}$ (including coordinate mappings, scene bounds, tracked boxes, and quantization parameters), and 2D tracks $\mathcal{Q}$:
\begin{equation}
    \mathcal{B}=\operatorname{Enc}\bigl(
    \bar{\mathcal{T}}^{s},\{\bar{\mathcal{T}}_t^{d}\},
    \mathbf{x}^{s},\{\mathbf{x}_t^{d}\},
    \theta,\mathcal{C},\mathcal{M},\mathcal{Q}\bigr).
\end{equation}
2D tracks support novel-time synthesis and evaluation (Sec.~\ref{sec:intermediate}). We tile 10-bit quantized features into monochrome images for HEVC~\cite{sullivan2012hevc} (x265) coding at fixed quantization parameter (QP). Static streams are single-frame, while dynamic streams exploit temporal redundancy. We encode anchors losslessly with octree and rANS coding and compress FP16 decoder weights with LZMA.

\noindent\textbf{Gaussian decoding.}
The phone decompresses the anchors and MLPs, decodes the HEVC streams, and reverses feature packing and quantization. Static anchors query the static triplane, and dynamic anchors query per-frame triplanes in tracked coordinates. As in TV-GS~\cite{kathariya2026_tvgs}, MLPs decode $K$ Gaussians per anchor $\mathbf{x}_i$ with centers $\boldsymbol{\mu}_{i,k,t}=\mathbf{x}_i+\mathbf{o}_{i,k,t}\odot\mathbf{l}_{i,t}$ for $k=1,\dots,K$, where $\mathbf{o}_{i,k,t}$ is the offset and $\mathbf{l}_{i,t}$ scales it. With $D_\theta$ denoting the decoder and tildes marking decoded triplanes, we render the target view as
\begin{equation}
    \hat{I}(\pi^{*},t)
    = \mathcal{R}\bigl(
        D_\theta(\mathbf{x}^{s},\widetilde{\mathcal{T}}^{s},\pi^{*})
        \cup
        D_\theta(\mathbf{x}_t^{d},\widetilde{\mathcal{T}}_t^{d},\pi^{*}),
        \pi^{*}
    \bigr).
\end{equation}
The MLPs predict offsets and scales from each anchor's displacement features $\mathbf{d}_i$ at time $t$, and color, opacity, and rotation from its appearance features $\mathbf{a}_i$. Positions and scales are view-independent, while color, opacity, and rotation depend on the target view, as in Scaffold-GS~\cite{lu2024scaffold}.

\subsection{Track-Guided Novel-Time Rendering}
\label{sec:intermediate}
Our representation renders input timestamps directly, and we interpolate in-between frames using 2D tracks stored in the bitstream. We estimate tracks with CoTracker3~\cite{karaev2025cotracker3} using only source frames and lift them to 3D using rendered dynamic depth. At $t=(1-\lambda)t_n+\lambda t_{n+1}$, we shift Gaussian centers and cross-fade their opacities as follows:
\begin{equation}\label{eq:track_guided}
\scalebox{0.94}{$\displaystyle
\begin{aligned}
(\boldsymbol{\mu}_n,\alpha_n)
&\mapsto (\boldsymbol{\mu}_n+\lambda\boldsymbol{\Delta}_{n\to n+1},\,(1-\lambda)\alpha_n),\\
(\boldsymbol{\mu}_{n+1},\alpha_{n+1})
&\mapsto (\boldsymbol{\mu}_{n+1}+(1-\lambda)\boldsymbol{\Delta}_{n+1\to n},\,\lambda\alpha_{n+1}).
\end{aligned}
$}
\end{equation}
For each dynamic Gaussian in frame $n$, $\boldsymbol{\Delta}_{n\to m}$ is the component-wise median 3D displacement to frame $m$ over tracks that start nearest the Gaussian's center. We render both sets with the shared static Gaussians, allowing either endpoint to supply newly visible content.

\subsection{Training Objectives}
\label{sec:training}

We freeze the geometry backbone and jointly train the triplane predictor $f_{\phi}$ and Gaussian decoder $D_{\theta}$ across scenes. We supervise rendered images $\hat{I}_t$ with input images $I_t$ using
\vspace{-1mm}
\begin{equation}\label{eq:losses}
    \begin{aligned}
        \mathcal{L}_{\mathrm{img}}
        &= 0.8\mathcal{L}_{\mathrm{bal}}
        + 0.2(1-\mathrm{SSIM}(\hat{I}_t,I_t)) \\
        &\quad + 0.1\mathcal{L}_{\mathrm{LPIPS}}
        + 0.05\mathcal{L}_{\mathrm{edge}} + 0.02\mathcal{L}_{\mathrm{tc}}.
    \end{aligned}
    \vspace{-1mm}
\end{equation}
The balanced loss $\mathcal{L}_{\mathrm{bal}}=0.7\,\ell_1(\hat{I}_t,I_t;1-M_t)+0.3\,\ell_1(\hat{I}_t,I_t;M_t)$ weights the background and moving regions separately, where $\ell_1$ is the mean absolute error within the specified mask. SSIM~\cite{wang2004ssim} and LPIPS~\cite{zhang2018lpips} provide structural and perceptual supervision, respectively. $\mathcal{L}_{\mathrm{edge}}$ measures image-gradient differences within $M_t$, and $\mathcal{L}_{\mathrm{tc}}$ encourages consistency between consecutive dynamic triplanes, inspired by TV-GS~\cite{kathariya2026_tvgs}. We follow 3DGS~\cite{kerbl20233d} for the $\ell_1$ and SSIM weights and further regularize Gaussian scale, opacity, and dynamic masks.

\noindent \textbf{Test-time refinement (TTR).} Feed-forward reconstruction provides a fast initialization but may miss scene-specific details. We therefore add a brief test-time refinement. Starting from the predicted representation, we directly optimize triplanes and decoder MLPs. Bypassing the triplane predictor and supervising one view per step keeps updates lightweight.

\section{Experiments}

\subsection{Implementation Details}

We use a frozen Pi3X~\cite{wang2026pi} geometry backbone with $518\times518$ inputs and 27 frames per training clip, and supervise 13 frames per update. We use 75K shared static anchors and approximately 8K dynamic anchors per frame.
Local 3D attention uses 4 blocks over 16 neighbors. Each displacement and appearance triplane has three $512\times512$ planes with 8 channels per plane. The cross-plane transformer uses 11 blocks, and 5 decoder MLPs generate $K=10$ Gaussians per anchor.
Our dynamic segmentation pipeline uses Qwen3-VL-32B~\cite{bai2025qwen3vl} and SAM 3~\cite{carion2026sam3}.
We train for 125K steps on four A6000 GPUs. At test time, our method reconstructs a new video in about 2 minutes, including dynamic segmentation.

\subsection{Datasets}\label{sec:exp_datasets}
\textbf{Training.}
We curate over 100K video clips, primarily from SpatialVID~\cite{wang2025spatialvid}, Pexels~\cite{pexels}, Kinetics~\cite{kay2017kinetics}, SA-V~\cite{ravi2025sam2}, and Stereo4D~\cite{jin2025stereo4d}, to cover diverse object and camera motion.

\noindent \textbf{Evaluation.}
We evaluate on DyCheck~\cite{gao2022monocular}, NVIDIA~\cite{yoon2020novel}, and TUM~\cite{sturm2012benchmark}. On DyCheck, the provided covisibility masks restrict scoring to regions visible in both the target and input views. We introduce Everyday4D, a benchmark of 30 clips (19 outdoor, 11 indoor). We exclude Everyday4D from training and will release it publicly, as the clip licenses permit redistribution. For posed evaluation, we estimate shared Everyday4D cameras with MegaSaM~\cite{li2025megasam} from source and held-out frames and refine them via bundle adjustment.

\noindent \textbf{Size reporting.}
We report sizes in MB for ZIP-compressed FP16 baseline outputs and our full bitstream, including triplanes, anchors, decoder MLPs, cameras, metadata, and 2D tracks. All metrics in Tab.~\ref{tab:feedforward_comparison} and Tab.~\ref{tab:ttr_comparison} are computed from renders produced after decoding these same files.

\subsection{Feed-Forward Reconstruction}\label{sec:exp_feedforward}
We compare with state-of-the-art feed-forward baselines in posed and pose-free settings (Fig.~\ref{fig:ffresults} and Tab.~\ref{tab:feedforward_comparison}). All methods use every other frame (stride 2, as in C4G~\cite{kim2026_c4g}) from 63-frame scenes at 30~fps. We evaluate held-out views at input timestamps on DyCheck and NVIDIA and the 31 in-between frames on TUM and Everyday4D. For novel times, baselines query arbitrary timestamps directly, and we use track-guided interpolation (Sec.~\ref{sec:intermediate}). For pose-free evaluation, each method estimates target cameras in one pass over source and held-out frames using its own backbone (VGGT for FL4N and NeoVerse, Pi3X for ours). We align the target cameras to each reconstruction using only source cameras. Reconstruction and motion tracking use only source images.

We achieve the lowest LPIPS in all 8 dataset--pose settings and the highest PSNR and SSIM in 7 of them (Tab.~\ref{tab:feedforward_comparison}).
The exception is pose-free DyCheck, where FL4N's~\cite{hong2026fl4n} latent decoder fills gaps with smooth content, likely explaining its higher PSNR and SSIM. Our static triplane keeps backgrounds consistent across frames, reducing ghosting and duplicated structures in novel views. In the posed setting, gains are largest on Everyday4D (Fig.~\ref{fig:gallery}), where large camera and object motion amplify depth errors in per-pixel methods. On TUM, we attribute our pose-free gain over the posed result to joint camera estimation, which avoids timing and calibration errors in the motion-capture poses.

\subsection{Scene-Specific Reconstruction}
Against state-of-the-art scene-specific methods, our method with test-time refinement achieves the best metrics after compression, with the smallest representation and the fastest reconstruction (under 10 minutes, Tab.~\ref{tab:ttr_comparison}).
Qualitatively, our method preserves geometry better, with fewer Gaussian spikes and duplicated structures than the baselines (Fig.~\ref{fig:ssresults}).

\subsection{Rate--Distortion Analysis}\label{sec:exp_rd}
Standard video codecs let us adjust the triplane bitrate to storage and bandwidth constraints (Fig.~\ref{fig:rd}).
At QP27, the feed-forward bitstream averages 4.3~MB per scene (16~Mbps) for a 63-frame clip at 30~fps. HEVC-coded triplanes account for 72\% of the bitstream, followed by anchors (23\%), decoder MLPs (4\%), 2D tracks (1\%), and cameras and metadata ($<0.1\%$).
Our method achieves the best quality at QP0 with and without poses.
At QP27, we still outperform the strongest feed-forward baseline in each setting while being at least $113\times$ smaller. After TTR at QP22, our representation is $16\times$ smaller than WorldTree~\cite{wang2026_worldtree}, the strongest scene-specific baseline. We train and refine the triplanes without quantization or HEVC, and they retain quality under compression, demonstrating our model's robustness (Fig.~\ref{fig:rd}).

\subsection{Applications and Extended Capabilities}\label{sec:exp_applications}
\noindent\textbf{Mobile playback and AR.}
A server reconstructs the captured video as a 4D scene and returns a compressed bitstream. On an iPhone~16, our app decodes triplanes with hardware HEVC and uses MLPs to recover Gaussians from sampled anchor features. Playback starts in 0.5\,s and runs at 51\,fps (Fig.~\ref{fig:applications}). Users can change viewpoints and scrub through time to revisit family memories or explore film clips. The app also isolates moving subjects for live AR overlays.

\noindent\textbf{Long-video reconstruction.}
With Pi3X, we generalize to 128 input frames, the maximum that fits in GPU memory (Fig.~\ref{fig:longvideo}, top). Our streaming variant, built on LingBot-Map~\cite{chen2026lingbotmap} and trained on 27-frame clips, reconstructs a video of over 1,250 frames at inference (Fig.~\ref{fig:longvideo}, bottom).

\subsection{Ablation Studies}
\noindent To save compute, we train all variants and the full model for 50K steps. Removing the pointwise encoder, local 3D attention, cross-plane transformer, or CDF warp lowers quality (Tab.~\ref{tab:ablations}). Removing static-dynamic decomposition prevents background reuse across frames and costs about 1~dB in novel-view PSNR. At QP22, per-frame boxes match the tracked box in quality but cost more storage, while a fixed box reduces size and quality. Temporal consistency across dynamic triplanes improves quality and reduces size. Removing dynamic masks costs 8.46~dB in dynamic-region PSNR. Shrinking them by 8~px (erosion) hurts quality more than equal expansion (dilation) and we use original masks for all evaluation. VLM proposals help detect missed moving objects, and shadow masks help in scenes with shadows.

\par\nolinenumbers %
\par\vspace{3pt}\noindent\begin{minipage}{\linewidth}
  \centering
  \includegraphics[width=\columnwidth]{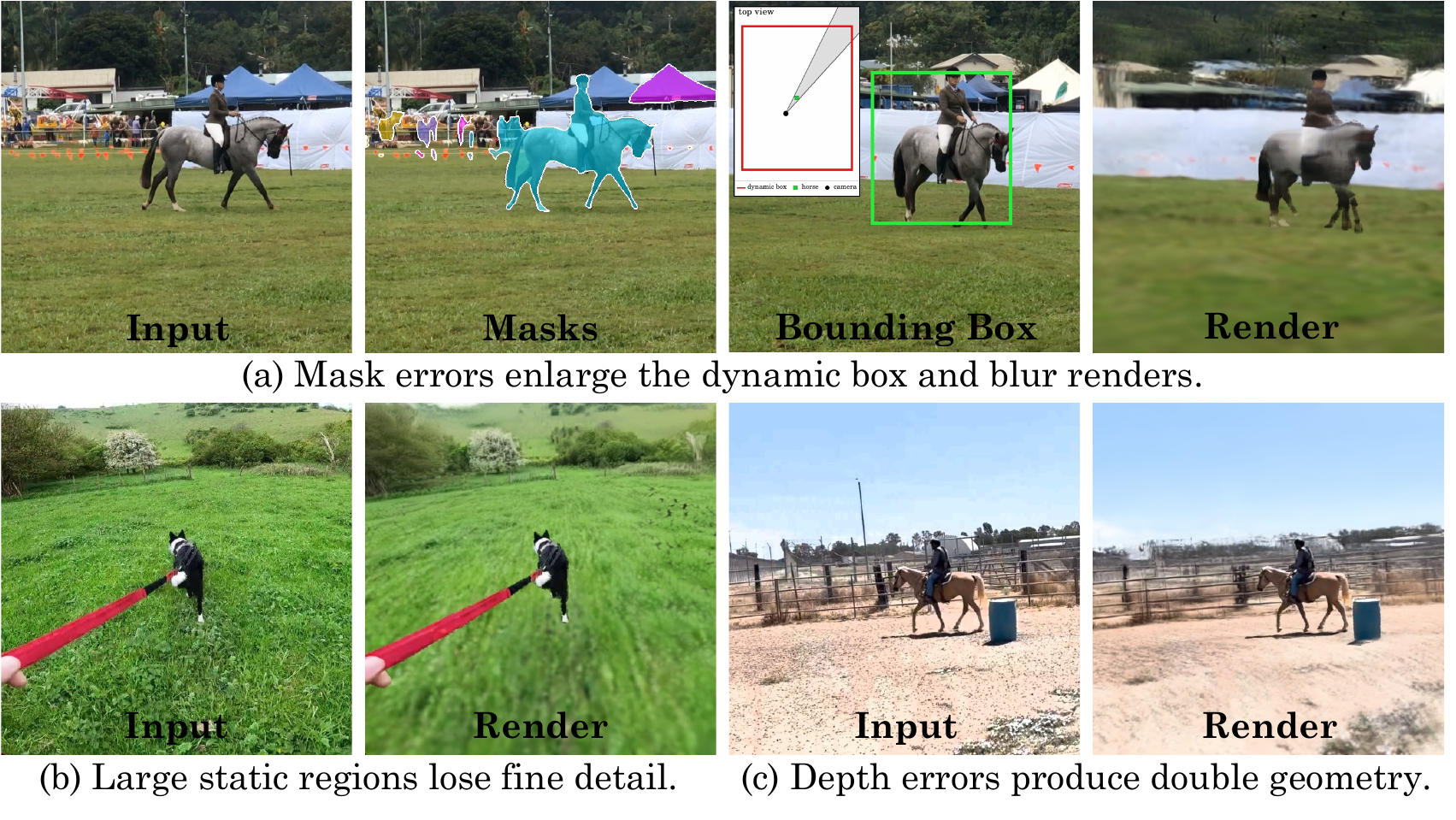}
  \vspace{-8mm}
  \captionof{figure}{\textbf{Failure cases} from mask, static-region, and depth errors.}
  \vspace{-1mm}

  \label{fig:limitations}
\end{minipage}\par\nobreak\vspace{3pt}
\linenumbers

\begingroup\csname @secpenalty\endcsname=10000 %
\section{Conclusion}
\endgroup
\noindent We present \method, a framework that reconstructs 4D scenes from casual videos and encodes them as compact bitstreams. Across datasets, we match or surpass state-of-the-art feed-forward methods while being at least $113\times$ smaller than the strongest baseline. With test-time refinement, the same representation achieves higher quality, smaller size, and shorter optimization time than the evaluated scene-specific methods. Everyday4D broadens evaluation to large camera motions common in casual videos, where existing methods often struggle. By combining 4D reconstruction, test-time refinement, and mobile playback in a single representation, \method makes high-quality 4D scenes from everyday videos practical to store, stream, and explore.

\noindent \textbf{Limitations.}
Segmentation errors carry into the reconstruction: foreground leakage causes ghosting, and oversized dynamic boxes cause blur (Fig.~\ref{fig:limitations}a). Large static regions can lose fine detail (Fig.~\ref{fig:limitations}b). Pose or depth errors from the frozen backbone misalign anchors and create double geometry, especially in textureless or occluded scenes (Fig.~\ref{fig:limitations}c).

\noindent \textbf{Acknowledgements.} We are grateful for the valuable feedback and insightful discussions provided by Mukund Varma, Kaousheik Jayakumar, Vedant Agrawal, Apoorva Kulkarni, Aryan Bhosale, Vaibhavi Lokegaonkar, and S Bala Prasanna.

{
    \small
    \bibliographystyle{ieeenat_fullname}
    \bibliography{main}
}

\clearpage
\appendix

\renewcommand{\topfraction}{0.9}\renewcommand{\bottomfraction}{0.8}\renewcommand{\textfraction}{0.07}
\renewcommand{\floatpagefraction}{0.8}\renewcommand{\dbltopfraction}{0.9}\renewcommand{\dblfloatpagefraction}{0.8}
\setcounter{topnumber}{4}\setcounter{bottomnumber}{3}\setcounter{totalnumber}{8}\setcounter{dbltopnumber}{3}

\newcounter{arxivpage}
\setcounter{arxivpage}{\value{page}}
\makeatletter
\let\arxiv@maketitlesupplementary\maketitlesupplementary
\renewcommand{\maketitlesupplementary}{\setcounter{page}{\value{arxivpage}}\arxiv@maketitlesupplementary}
\makeatother

\clearpage
\setcounter{page}{1}
\maketitlesupplementary
\renewcommand{\thesection}{\Alph{section}}

In this supplementary material, we present additional experiments (Sec.~\ref{supp:experiments}), dataset details (Sec.~\ref{supp:datasets}), implementation details (Sec.~\ref{supp:implementation}), and limitations and failure cases (Sec.~\ref{supp:limitations}).

\section{Additional Experiments}
\label{supp:experiments}

\subsection{Storage Comparison with Compressed Baselines}
\label{supp:compressed_baselines}

\begin{table*}[!t]
\centering
\small
\caption{Size (MB per clip) and quality of NeoVerse after compression, and of ours (--: setting not evaluated). Compressors either lose much quality or stay large, while ours is smaller and better than every compressed NeoVerse.}
\label{tab:supp_compress_neoverse}
\vspace{-6pt}
\resizebox{\textwidth}{!}{%
\begin{tabular}{l rcc rcc rcc}
\toprule
 & \multicolumn{3}{c}{NVIDIA} & \multicolumn{3}{c}{TUM} & \multicolumn{3}{c}{Everyday4D} \\
\cmidrule(lr){2-4}\cmidrule(lr){5-7}\cmidrule(lr){8-10}
Method & MB & PSNR$\uparrow$ & LPIPS$\downarrow$ & MB & PSNR$\uparrow$ & LPIPS$\downarrow$ & MB & PSNR$\uparrow$ & LPIPS$\downarrow$ \\
\midrule
Uncompressed (FP32) & 910.40 & 18.46 & \second{0.241} & 910.40 & \second{23.30} & \second{0.156} & 811.42 & \second{18.74} & \second{0.297} \\
FP16\,+\,Zstandard & 204.80 & 18.46 & \second{0.241} & 207.20 & \second{23.30} & \second{0.156} & 172.13 & \second{18.74} & \second{0.297} \\
LightGaussian (prune 66\,\%) & \second{73.50} & 10.24 & 0.622 & \second{72.08} & 12.17 & 0.600 & \second{58.22} & 11.70 & 0.620 \\
FCGS ($\lambda = 4{\times}10^{-4}$) & 214.68 & 18.37 & 0.248 & 202.04 & 23.18 & 0.172 & 176.76 & 18.56 & 0.317 \\
FCGS ($\lambda = 8{\times}10^{-4}$) & 192.70 & 18.35 & 0.259 & 191.71 & 23.11 & 0.177 & 162.60 & 18.51 & 0.324 \\
C3DGS (default codebooks) & 149.34 & \second{18.47} & \second{0.241} & -- & -- & -- & 114.42 & 18.21 & 0.312 \\
C3DGS (256 codebooks) & -- & -- & -- & 144.23 & 22.93 & \second{0.156} & -- & -- & -- \\
\midrule
\method (QP\,27) & \best{4.40} & \best{20.53} & \best{0.185} & \best{4.36} & \best{24.21} & \best{0.143} & \best{4.02} & \best{22.33} & \best{0.220} \\
\bottomrule
\end{tabular}}
\end{table*}

\begin{table*}[!t]
\centering
\small
\caption{Size (MB per clip) and quality of MoVieS after compression, and of ours. The compressors are run on one per-time Gaussian set per clip, so their rows are scored only on the views rendered from that set (one view per clip on TUM and Everyday4D, six on NVIDIA); the last row scores ours on exactly the same views. On the same views, ours is more than $200\times$ smaller than every near-lossless MoVieS variant and has a higher PSNR on every dataset and a lower LPIPS on NVIDIA and TUM.}
\label{tab:supp_compress_movies}
\vspace{-6pt}
\resizebox{\textwidth}{!}{%
\begin{tabular}{l rcc rcc rcc}
\toprule
 & \multicolumn{3}{c}{NVIDIA} & \multicolumn{3}{c}{TUM} & \multicolumn{3}{c}{Everyday4D} \\
\cmidrule(lr){2-4}\cmidrule(lr){5-7}\cmidrule(lr){8-10}
Method & MB & PSNR$\uparrow$ & LPIPS$\downarrow$ & MB & PSNR$\uparrow$ & LPIPS$\downarrow$ & MB & PSNR$\uparrow$ & LPIPS$\downarrow$ \\
\midrule
\multicolumn{10}{l}{\emph{All views}} \\
Uncompressed (FP32) & 12695.62 & 20.07 & \second{0.163} & 13273.26 & \second{20.09} & \second{0.202} & 9718.27 & \second{21.16} & \second{0.210} \\
FP16\,+\,Zstandard & \second{3501.88} & \second{20.08} & \second{0.163} & \second{4115.85} & \second{20.09} & \second{0.202} & \second{2952.15} & \second{21.16} & \second{0.210} \\
\method (QP\,27) & \best{4.26} & \best{21.34} & \best{0.158} & \best{4.47} & \best{20.74} & \best{0.192} & \best{3.98} & \best{24.09} & \best{0.199} \\
\midrule
\multicolumn{10}{l}{\emph{Views of the compressed set}} \\
Uncompressed (FP32) & 12695.62 & \second{19.52} & \second{0.181} & 13273.26 & \second{18.77} & \second{0.220} & 9718.27 & \second{20.45} & \best{0.185} \\
LightGaussian (prune 0\,\%) & 4814.68 & \second{19.52} & \second{0.181} & 6190.07 & \second{18.77} & \second{0.220} & 4412.76 & 20.44 & \second{0.186} \\
LightGaussian (prune 66\,\%) & 1644.24 & 17.63 & 0.268 & 2052.10 & 14.64 & 0.283 & 1458.44 & 14.77 & 0.383 \\
LightGaussian (prune 90\,\%) & \second{503.47} & 10.60 & 0.516 & \second{593.08} & 9.82 & 0.478 & \second{423.15} & 9.32 & 0.660 \\
C3DGS (default codebooks) & 1087.56 & 19.51 & 0.188 & 1431.55 & 18.47 & 0.231 & 970.50 & 20.28 & 0.206 \\
C3DGS (1024 codebooks) & 1050.72 & \second{19.52} & 0.189 & 1382.74 & 18.47 & 0.234 & 941.95 & 20.28 & 0.208 \\
C3DGS (256 codebooks) & 1013.38 & \second{19.52} & 0.190 & 1338.58 & 18.46 & 0.235 & 914.26 & 20.28 & 0.210 \\
\method (QP\,27, same views) & \best{4.26} & \best{21.06} & \best{0.161} & \best{4.47} & \best{20.01} & \best{0.187} & \best{3.98} & \best{23.26} & 0.211 \\
\bottomrule
\end{tabular}}
\end{table*}

\begin{figure*}[!t]
\centering
\includegraphics[width=0.85\textwidth]{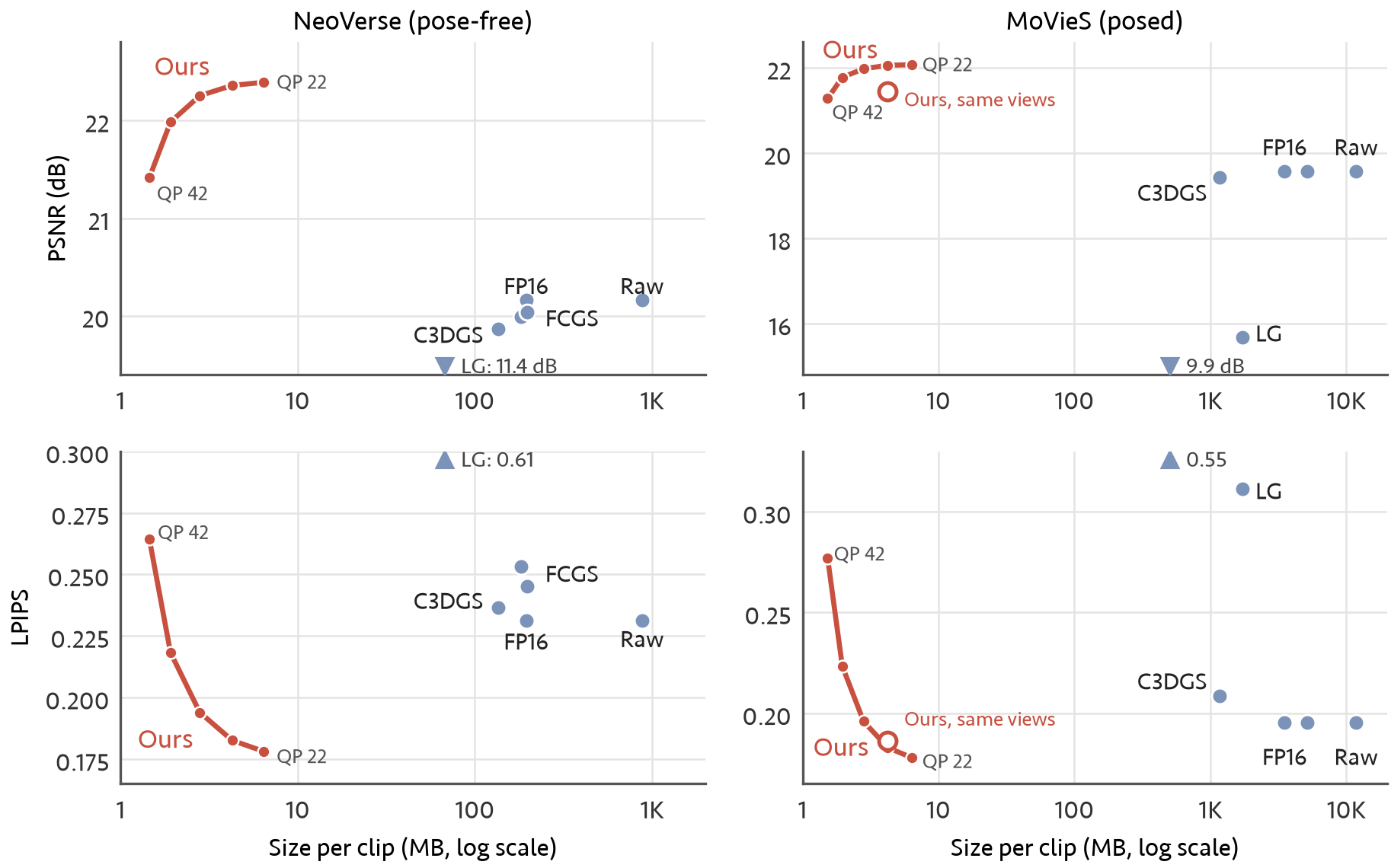}
\caption{PSNR and LPIPS vs.\ size per clip of the compressed baselines and of ours (QP 22--42), averaged over NVIDIA, TUM and Everyday4D. Raw: uncompressed; FP16: FP16\,+\,Zstandard; LG: LightGaussian. The MoVieS baselines are scored on the views of their compressed per-time set (Tab.~\ref{tab:supp_compress_movies}), and the hollow red point is ours at QP\,27 on the same views; the NeoVerse C3DGS point uses the default codebooks on NVIDIA and Everyday4D and 256 codebooks on TUM. At QP 22--27, ours has a higher PSNR and a lower LPIPS than every compressed baseline while being more than $10\times$ smaller, and on the same views as the MoVieS baselines it keeps this lead on average.}
\label{fig:supp_compress_rd}
\end{figure*}

Tab.~\ref{tab:feedforward_comparison} reports the baseline sizes as ZIP-compressed FP16 files.
A natural question is whether existing Gaussian compressors close this gap.
We therefore compress the outputs of NeoVerse~\cite{yang2026_neoverse}, a strong pose-free baseline, and MoVieS~\cite{lin2026_movies}, the strongest posed baseline, with three published compressors: LightGaussian~\cite{fan2024_lightgaussian} (pruning and vector quantization), C3DGS~\cite{niedermayr2024_compressed3dgs} (vector quantization) and FCGS~\cite{chen2025_fcgs} (a feed-forward compressor).
We use the official code without finetuning and also report FP16 values coded with Zstandard~\cite{collet2021_zstd} as a lossless reference.
Anchor-based codecs such as HAC++~\cite{chen2025_hacpp} do not apply here, because they fit their own anchors to the images of each scene.

Tabs.~\ref{tab:supp_compress_neoverse} and~\ref{tab:supp_compress_movies} and Fig.~\ref{fig:supp_compress_rd} show that the compressors either lose much quality or save little space.
For example, LightGaussian at its default 66\,\% pruning loses 7 to 11\,dB on NeoVerse, while FCGS keeps the quality but stays close to the FP16 size.
The smallest compressed baselines that stay within 0.5\,dB of their uncompressed quality are still 33 to 40$\times$ (NeoVerse) and more than 200$\times$ (MoVieS) larger than ours, and ours has a higher PSNR in every case; for MoVieS this also holds when ours is scored on the same views as the compressed sets (Tab.~\ref{tab:supp_compress_movies}).
Generic Gaussian compressors therefore do not replace a representation that is designed for compression.

\subsection{Effect of the Tracked Box}
\label{supp:snapping}

\begin{table}[!ht]
\centering
\small
\caption{Change of the dynamic-stream size and of the PSNR when the box rule is changed at inference (15 NVIDIA and TUM clips, QP27). Only the tracked box keeps the stream small without losing quality.}
\label{tab:supp_snapping}
\vspace{-6pt}
\begin{tabular}{lcc}
\toprule
Variant & $\Delta$Dyn.\ size & $\Delta$PSNR (dB) \\
\midrule
Tracked box (ours)    & -- & -- \\
w/o 5-frame size max  & $+$23.5\,\% & $+$0.08 \\
w/o 2\,\% pad         & $+$3.5\,\% & $+$0.01 \\
Fixed clip-max size   & $-$37.6\,\% & $-$0.23 \\
World-fixed box       & $-$11.1\,\% & $-$0.30 \\
Plain per-frame box   & $+$57.1\,\% & $+$0.05 \\
\bottomrule
\end{tabular}
\end{table}

\begin{figure}[!ht]
\centering
\includegraphics[width=\linewidth]{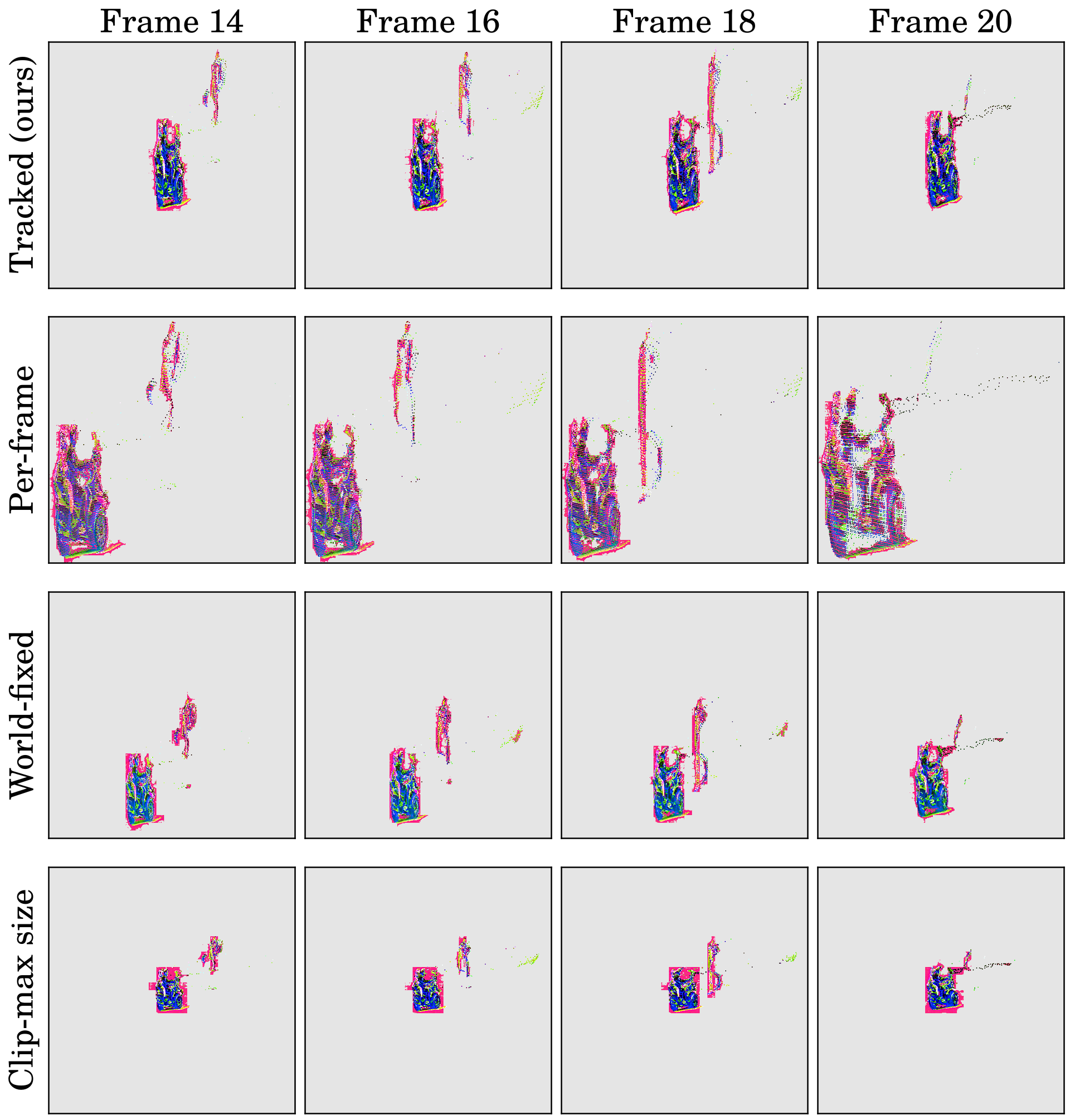}
\caption{Dynamic appearance xy plane of the Everyday4D motorbike-and-pedestrian clip (E11) at input frames 14, 16, 18 and 20 for four box rules (8 channels shown as RGB with one shared PCA basis; empty texels in grey). The tracked box keeps the motorbike at the same place and size from frame to frame, while the per-frame box pushes it into a corner and resizes it, the world-fixed box lets it drift across the plane, and the clip-max size keeps it small.}
\label{fig:supp_box_planes}
\end{figure}

The dynamic triplanes are splatted in a box that follows the moving subjects (Sec.~\ref{sec:projection}).
Here we test how the box rule affects the bitstream.
On the 15 NVIDIA and TUM clips, we change the box of the final model at inference: we remove the 5-frame size maximum or the pad, use one clip-wide size, or replace the tracked box by a world-fixed box or by a plain per-frame box.
We encode each variant at QP27 and compare its dynamic-stream size and PSNR with those of the tracked box.

The world-fixed box and a single clip-wide size make the stream smaller but lower the PSNR, because the subject gets fewer texels, while the plain per-frame box matches the quality of the tracked box but needs 57\,\% more dynamic bytes, because its box jumps every frame (Tab.~\ref{tab:supp_snapping}).
The tracked box keeps the subject at the same place and scale in the plane (Fig.~\ref{fig:supp_box_planes}).
Removing the size maximum or the pad costs more bytes for almost no gain in quality.
This complements the fixed-box ablation in Tab.~\ref{tab:ablations}, which retrains the model with one box per clip and loses 1.77\,dB at QP22 on all datasets; here only the box rule changes at inference, on NVIDIA and TUM, whose cameras move little.
A tracked box therefore gives the best trade-off between size and quality.

\subsection{Simple Triplane Predictor Baseline}
\label{supp:simple_predictor}

\begin{table}[!ht]
\centering
\small
\caption{Change when the full triplane predictor is replaced by a simple linear one (pose-free, held-out frames). The simple predictor is clearly worse on every metric, so the learned encoders and attention blocks are needed.}
\label{tab:supp_simple_predictor}
\vspace{-6pt}
\resizebox{\linewidth}{!}{%
\begin{tabular}{lcccc}
\toprule
Clips & $\Delta$PSNR & $\Delta$SSIM & $\Delta$LPIPS & $\Delta$Subj.\ PSNR \\
\midrule
NVIDIA\,+\,TUM (15)   & $-$1.35 & $-$0.047 & $+$0.092 & $-$0.93 \\
Validation set (48) & $-$1.49 & $-$0.051 & $+$0.080 & $-$1.61 \\
\bottomrule
\end{tabular}}
\end{table}

Our triplane predictor uses pointwise encoders, local 3D attention and a cross-plane transformer (Sec.~\ref{sec:projection}).
We test whether this capacity is needed, or whether a much simpler predictor gives similar quality.
In the simple predictor, one linear layer maps the same per-anchor inputs to the triplane features, and the attention blocks are removed (0.63M instead of 98.31M parameters); the splatting and the decoders are unchanged.
We train both models with the same reduced schedule and evaluate them in the pose-free setting on the 15 NVIDIA and TUM clips and on 48 clips of our held-out validation set.

The simple predictor is 1.35\,dB (NVIDIA\,+\,TUM) and 1.49\,dB (validation set) lower in PSNR, with lower SSIM and higher LPIPS (Tab.~\ref{tab:supp_simple_predictor}).
The learned encoders and attention blocks are therefore needed for quality.

\subsection{Effect of CoTracker3 Tracks on Novel-Time Rendering}
\label{supp:tracks}

\begin{table*}[!t]
\centering
\small
\caption{In-between views rendered with different interpolation rules, on the whole frame (Full) and on the dynamic pixels (Dynamic). Track-guided interpolation is best or tied on every metric, with the largest gains on the dynamic pixels.}
\label{tab:supp_tracks}
\vspace{-6pt}
\resizebox{\linewidth}{!}{%
\begin{tabular}{llcccccc}
\toprule
 & & \multicolumn{3}{c}{Full} & \multicolumn{3}{c}{Dynamic} \\
\cmidrule(lr){3-5}\cmidrule(lr){6-8}
Set & Rule & PSNR$\uparrow$ & SSIM$\uparrow$ & LPIPS$\downarrow$ & PSNR$\uparrow$ & SSIM$\uparrow$ & LPIPS$\downarrow$ \\
\midrule
TUM, pose-free & Nearest frame        & 23.25 & 0.806 & 0.151 & 22.42 & 0.701 & 0.198 \\
               & Image cross-fade     & 23.87 & 0.816 & 0.150 & 24.03 & 0.736 & 0.196 \\
               & Gaussian cross-fade  & 23.69 & 0.813 & 0.151 & 23.65 & 0.725 & 0.200 \\
               & One-sided motion     & \second{23.90} & \second{0.824} & \second{0.147} & \second{24.04} & \second{0.761} & \second{0.186} \\
               & Track-guided (ours)  & \best{24.21} & \best{0.832} & \best{0.143} & \best{25.14} & \best{0.786} & \best{0.177} \\
\midrule
Everyday4D, posed & Nearest frame        & 22.01 & 0.751 & 0.219 & 16.80 & 0.497 & 0.254 \\
                  & Image cross-fade     & 22.85 & 0.755 & 0.222 & 18.46 & 0.515 & 0.271 \\
                  & Gaussian cross-fade  & 22.05 & 0.749 & 0.225 & 17.20 & 0.488 & 0.269 \\
                  & One-sided motion     & \second{23.84} & \second{0.780} & \second{0.200} & \second{21.50} & \second{0.722} & \second{0.165} \\
                  & Track-guided (ours)  & \best{24.09} & \best{0.784} & \best{0.199} & \best{22.26} & \best{0.740} & \best{0.163} \\
\midrule
Everyday4D, pose-free & Nearest frame        & 20.91 & 0.682 & 0.235 & 15.92 & 0.441 & \second{0.272} \\
                      & Image cross-fade     & 21.65 & 0.685 & 0.238 & 17.45 & 0.459 & 0.287 \\
                      & Gaussian cross-fade  & 20.93 & 0.679 & 0.241 & 16.27 & 0.433 & 0.283 \\
                      & One-sided motion     & \second{22.12} & \second{0.699} & \second{0.221} & \second{18.82} & \second{0.572} & \best{0.204} \\
                      & Track-guided (ours)  & \best{22.33} & \best{0.703} & \best{0.220} & \best{19.34} & \best{0.585} & \best{0.204} \\
\bottomrule
\end{tabular}}
\end{table*}

\begin{figure*}[!t]
\centering
\includegraphics[width=\linewidth]{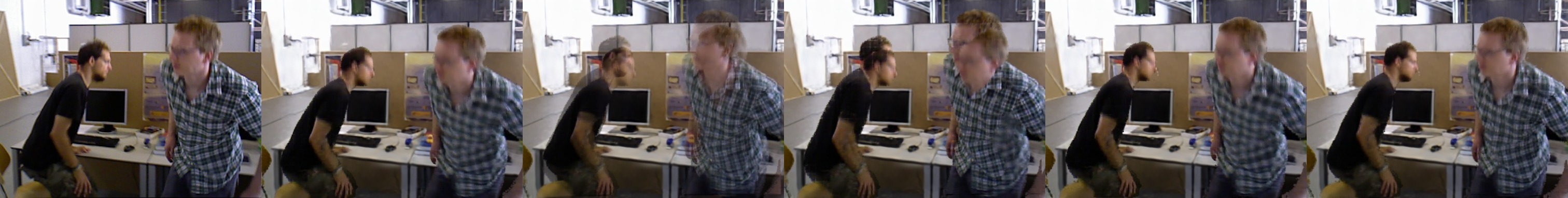}\\[1pt]
\includegraphics[width=\linewidth]{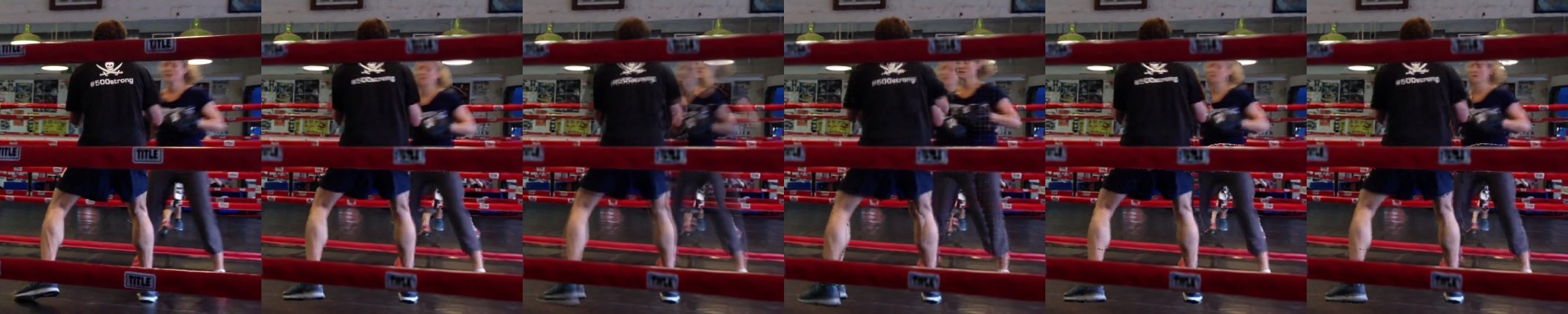}\\[1pt]
{\footnotesize\setlength{\tabcolsep}{0pt}%
\begin{tabular}{*{6}{>{\centering\arraybackslash}p{0.1666\linewidth}}}
GT & Nearest frame & Image cross-fade & Gaussian cross-fade & One-sided motion & Track-guided (ours)
\end{tabular}}
\caption{In-between views cropped to the dynamic region for TUM (top) and Everyday4D (bottom), pose-free. The track-guided rule moves the subjects to the right place, while blending without motion creates ghosts.}
\label{fig:supp_tracks}
\end{figure*}

\method predicts dynamic Gaussians only at the input frames, so rendering an in-between time needs an interpolation rule.
We test whether the track-guided rule of Sec.~\ref{sec:intermediate}, which moves the Gaussians along CoTracker3~\cite{karaev2025cotracker3} tracks, is better than simpler rules.
We compare it with four rules: using the nearest input frame, blending the renders of the two neighbouring frames (image cross-fade), blending their Gaussians without moving them (Gaussian cross-fade), and moving only the nearer frame's Gaussians (one-sided motion).
All rules use the same predicted model and cameras, and we evaluate them on the in-between views of TUM (pose-free) and Everyday4D (posed and pose-free), on the whole frame and on the dynamic pixels.

The track-guided rule is best or tied on every metric in every setting (Tab.~\ref{tab:supp_tracks}).
On the dynamic pixels, it improves over the nearest frame by 2.7 to 5.5\,dB and over the image cross-fade by 1.1 to 3.8\,dB.
Blending without motion creates ghosts rather than motion, and moving both neighbours is better than moving only the nearer one (Fig.~\ref{fig:supp_tracks}).
The tracks are therefore important for rendering motion between input frames.

\subsection{Bitstream Size after Test-Time Refinement}
\label{supp:ttr_size}

\begin{table}[!ht]
\centering
\small
\caption{TTR vs.\ the FF prediction it starts from (mean over DyCheck, NVIDIA and TUM): size ratio at the same QP and the PSNR gain of TTR over FF at the same size (--: outside the FF range). TTR costs up to 12.5\,\% more bytes but is better than FF at the same size up to QP32.}
\label{tab:supp_ttr_size}
\vspace{-6pt}
\begin{tabular}{lcc}
\toprule
QP & Size (TTR / FF) & $\Delta$PSNR at same size (dB) \\
\midrule
12 & 1.116 & -- \\
22 & 1.125 & $+1.82$ \\
27 & 1.103 & $+1.56$ \\
32 & 1.073 & $+1.00$ \\
37 & 1.040 & $-0.48$ \\
42 & 1.011 & $-2.53$ \\
\bottomrule
\end{tabular}
\end{table}

Test-time refinement (TTR) refines the predicted triplanes and decoder for each scene (Sec.~\ref{sec:training}).
We test whether this makes the bitstream larger and whether the extra bytes are worth it.
On DyCheck, NVIDIA and TUM, we encode the feed-forward (FF) prediction and its TTR result at six QPs and compare their sizes and PSNR; everything except the refinement is shared.

At the same QP, TTR makes the bitstream up to 12.5\,\% larger (at QP22, where the TTR bitstream on these datasets is 7.2\,MB on average; the 6.7\,MB of Tab.~\ref{tab:ttr_comparison} also averages over Everyday4D), and the gap shrinks at coarser QPs (Tab.~\ref{tab:supp_ttr_size}).
The extra bytes are in the triplane streams, mostly the dynamic displacement planes.
At the same size, TTR is still better up to QP32 (+1.82\,dB at QP22) but worse at QP37 and QP42, where its fine detail does not survive quantization.
TTR is therefore worth its extra bytes at the operating points we use.

\subsection{Dynamic-Region Evaluation}
\label{supp:dynamic_metrics}

\begin{table*}[!t]
\centering
\small
\caption{Dynamic-region PSNR / SSIM / LPIPS and static PSNR of the feed-forward methods (on Everyday4D, dynamic PSNR and SSIM only; pose-free baselines use VGGT target cameras, pose-free \method uses Pi3X). \method is best on the dynamic region in every posed cell and has the highest pose-free dynamic PSNR on every dataset except DyCheck.}
\label{tab:supp_dyn_ff}
\vspace{-6pt}
\resizebox{\linewidth}{!}{%
\begin{tabular}{l cccc cccc cccc cc}
\toprule
 & \multicolumn{4}{c}{DyCheck} & \multicolumn{4}{c}{NVIDIA} & \multicolumn{4}{c}{TUM} & \multicolumn{2}{c}{Everyday4D} \\
\cmidrule(lr){2-5}\cmidrule(lr){6-9}\cmidrule(lr){10-13}\cmidrule(lr){14-15}
Method & PSNR$\uparrow$ & SSIM$\uparrow$ & LPIPS$\downarrow$ & Static$\uparrow$ & PSNR$\uparrow$ & SSIM$\uparrow$ & LPIPS$\downarrow$ & Static$\uparrow$ & PSNR$\uparrow$ & SSIM$\uparrow$ & LPIPS$\downarrow$ & Static$\uparrow$ & PSNR$\uparrow$ & SSIM$\uparrow$ \\
\midrule
\multicolumn{15}{l}{\emph{Posed}} \\
4DGT~\cite{xu2025_4dgt}       & 12.76 & 0.292 & 0.527 & 16.45 & 17.30 & 0.447 & 0.382 & \second{21.17} & 19.19 & 0.555 & 0.360 & 18.24 & 15.06 & 0.388 \\
MoVieS~\cite{lin2026_movies}  & 12.71 & 0.291 & \second{0.448} & \second{18.24} & \second{17.33} & \second{0.465} & \second{0.240} & 20.96 & \second{20.59} & \second{0.632} & \second{0.209} & \second{20.10} & \second{16.35} & \second{0.451} \\
C4G~\cite{kim2026_c4g}        & \second{12.77} & \second{0.323} & 0.625 & 17.49 & 14.14 & 0.346 & 0.566 & 17.83 & 19.17 & 0.502 & 0.473 & 18.57 & 14.63 & 0.362 \\
\method                       & \best{13.41} & \best{0.339} & \best{0.401} & \best{18.83} & \best{18.58} & \best{0.517} & \best{0.184} & \best{22.58} & \best{23.20} & \best{0.722} & \best{0.203} & \best{20.26} & \best{22.26} & \best{0.740} \\
\midrule
\multicolumn{15}{l}{\emph{Pose-free}} \\
NeoVerse~\cite{yang2026_neoverse} & 11.35 & 0.206 & \second{0.521} & \second{17.22} & \second{15.55} & 0.354 & \second{0.267} & \second{19.12} & \second{23.26} & \second{0.702} & \best{0.174} & \second{23.55} & 15.16 & 0.374 \\
FL4N~\cite{hong2026fl4n}          & \best{13.17} & \best{0.329} & 0.607 & \best{17.84} & 15.21 & \second{0.401} & 0.761 & 17.88 & 22.14 & 0.676 & 0.189 & 22.39 & \second{17.07} & \second{0.461} \\
\method                           & \second{11.99} & \second{0.258} & \best{0.458} & 16.55 & \best{18.43} & \best{0.510} & \best{0.203} & \best{21.01} & \best{25.14} & \best{0.786} & \second{0.177} & \best{24.10} & \best{19.34} & \best{0.585} \\
\bottomrule
\end{tabular}}
\end{table*}

The moving subject often covers a small part of the image, so full-frame metrics are dominated by the static background.
We therefore also score the renders of the main-paper tables on the dynamic pixels only.
For each test view, the dynamic region comes from our masks of the neighbouring input frames (projected into the test camera on NVIDIA) and is the same for every method; on DyCheck, where this projection is unreliable, we mark the pixels that change over time in the ground-truth frames.
We report PSNR, SSIM and LPIPS inside this region and PSNR outside it (static).

In the posed setting, \method is best on all dynamic-region metrics of all four datasets, with a dynamic PSNR 0.64 to 5.91\,dB above the next method (Tab.~\ref{tab:supp_dyn_ff}).
In the pose-free setting, it leads in dynamic PSNR and SSIM on NVIDIA, TUM and Everyday4D by 1.88 to 2.88\,dB, and is behind FL4N on DyCheck (\cref{supp:dycheck_analysis}).
The gains of \method therefore also hold on the moving content, not only on the background.

\subsection{Pose-Free Comparison on DyCheck}
\label{supp:dycheck_analysis}

\begin{table}[!ht]
\centering
\small
\caption{Pose-free DyCheck results on the full frame (inside the covisibility masks, as in Tab.~\ref{tab:feedforward_comparison}), the dynamic region and the static region. FL4N leads in PSNR and SSIM and \method has the lowest full-frame and dynamic LPIPS. Even though PSNR and SSIM favour FL4N and NeoVerse, their renderings are blurred or broken (Fig.~\ref{fig:supp_dycheck_qual}).}
\label{tab:supp_dycheck}
\vspace{-6pt}
\begin{tabular}{lccc}
\toprule
 & NeoVerse & FL4N & \method \\
\midrule
Full PSNR$\uparrow$        & 15.82 & \best{16.64} & \second{15.29} \\
Full SSIM$\uparrow$        & 0.400 & \best{0.481} & \second{0.406} \\
Full LPIPS$\downarrow$     & \second{0.267} & 0.294 & \best{0.258} \\
Dynamic PSNR$\uparrow$     & 11.35 & \best{13.17} & \second{11.99} \\
Dynamic SSIM$\uparrow$     & 0.206 & \best{0.329} & \second{0.258} \\
Dynamic LPIPS$\downarrow$  & \second{0.521} & 0.607 & \best{0.458} \\
Static PSNR$\uparrow$      & \second{17.22} & \best{17.84} & 16.55 \\
\bottomrule
\end{tabular}
\end{table}

\begin{figure*}[!t]
\centering
\includegraphics[width=\linewidth]{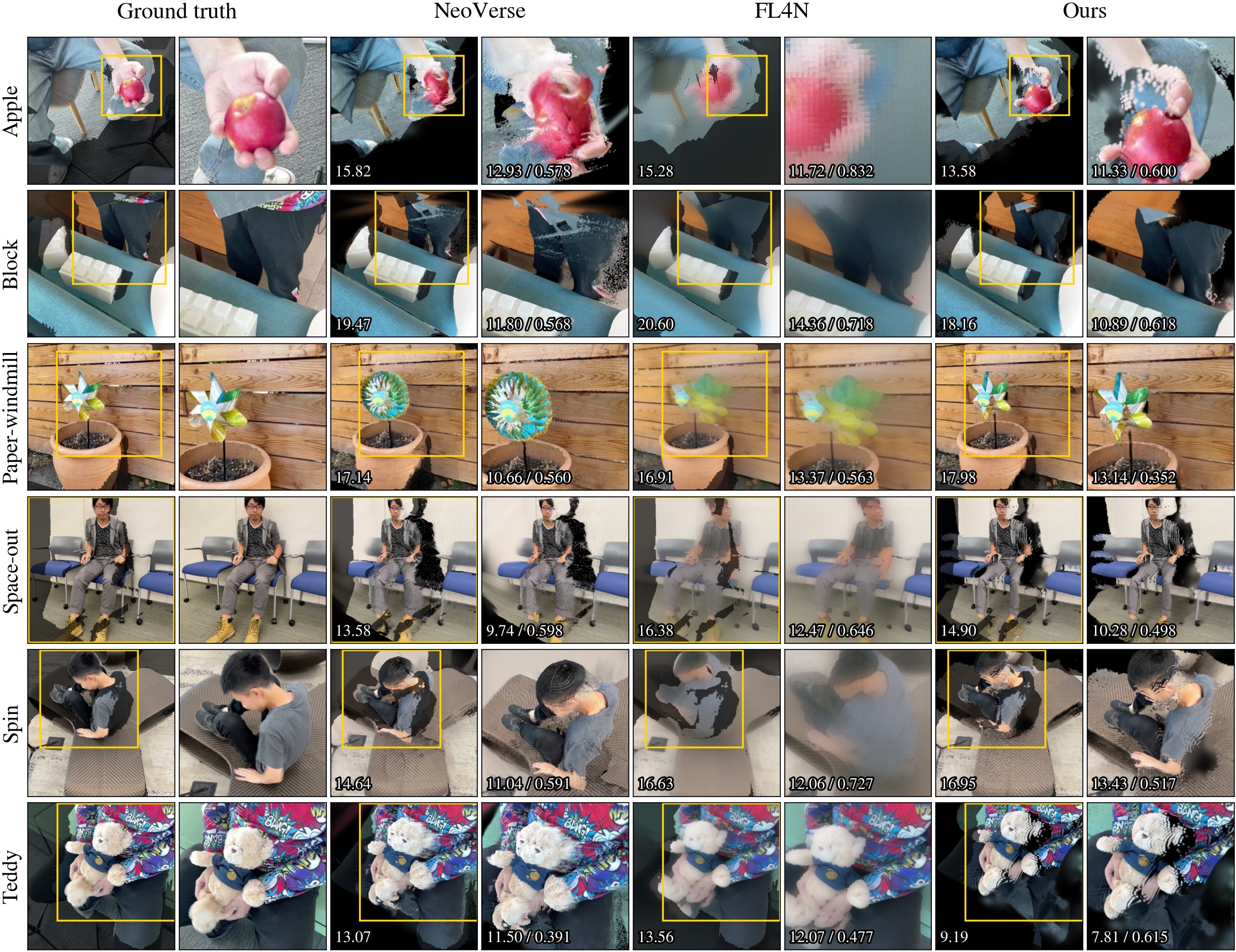}
\caption{Pose-free DyCheck held-out views of all six clips, with the target cameras of each method's own backbone. Per clip we show, among three fixed test views, the one with the largest dynamic region, as the full view (dimmed pixels lie outside the evaluation mask) and as a crop of the dynamic region (yellow box). Numbers: masked PSNR of the view and dynamic-region PSNR\,/\,LPIPS of the crop. FL4N is blurred and ghosted and NeoVerse has holes, while \method keeps sharp texture.}
\label{fig:supp_dycheck_qual}
\end{figure*}

On pose-free DyCheck, FL4N and NeoVerse achieve a higher PSNR than \method (Tab.~\ref{tab:feedforward_comparison}), the only such case among our benchmarks.
We examine where this gap comes from with the dynamic-region metrics of \cref{supp:dynamic_metrics} and a visual comparison of all six clips.

FL4N has the higher PSNR and SSIM, but the highest dynamic LPIPS, while \method has the lowest full-frame and dynamic LPIPS (Tab.~\ref{tab:supp_dycheck}).
Fig.~\ref{fig:supp_dycheck_qual} shows why: FL4N's renderings are strongly blurred, keeping 32\,\% of the ground-truth gradient energy against 80\,\% for \method, and its moving parts are ghosted, while NeoVerse is sharper but has holes and broken moving parts.
At these far-away test cameras every method is misregistered by 6 to 15 pixels, and under such offsets PSNR and SSIM favour blur: on these views, blurring our renderings raises our PSNR by 0.88\,dB and SSIM by 0.06, while LPIPS rises by 0.22.
DyCheck also has the largest median difference between the two camera estimates (Tab.~\ref{tab:supp_camdiff}), and with the dataset cameras \method is best among the posed methods on all DyCheck dynamic-region metrics (Tab.~\ref{tab:supp_dyn_ff}).
The pose-free DyCheck gap therefore reflects camera error and the preference of PSNR for blur more than the visual quality of the reconstructions.

\subsection{Camera Protocol for Pose-Free Evaluation}
\label{supp:posefree_cams}

\begin{table}[!ht]
\centering
\caption{Difference between the aligned VGGT and Pi3X target cameras (median / mean / 90th percentile of rotation, and of centre distance relative to the median depth). The two camera sets agree closely on TUM and NVIDIA, and DyCheck has the largest median rotation difference.}
\label{tab:supp_camdiff}
\vspace{-6pt}
\resizebox{\linewidth}{!}{%
\begin{tabular}{lcc}
\toprule
Dataset & Rotation ($^\circ$) & Centre ($\times$ depth) \\
\midrule
DyCheck    & 1.42 / 1.69 / 3.45 & 0.031 / 0.037 / 0.062 \\
NVIDIA     & 0.34 / 0.41 / 0.75 & 0.007 / 0.008 / 0.015 \\
TUM        & 0.10 / 0.13 / 0.24 & 0.002 / 0.004 / 0.008 \\
Everyday4D & 0.34 / 1.45 / 4.20 & 0.007 / 0.042 / 0.103 \\
\bottomrule
\end{tabular}}
\end{table}

In the pose-free setting the target cameras must be estimated, and each method estimates them with its own backbone: VGGT~\cite{wang2025_vggt} for FL4N and NeoVerse, and Pi3X~\cite{wang2026pi} for \method (Sec.~\ref{sec:exp_feedforward}).
We describe these steps and measure how much the two camera sets differ.
The backbone receives the input and test frames and predicts only their camera poses.
The input cameras are then refined with the same bundle adjustment for all methods, and the test cameras are mapped into each method's scene frame with a scale, rotation and intrinsics fitted on the input cameras only.

The aligned VGGT and Pi3X cameras agree closely on TUM and NVIDIA, with a median rotation difference of 0.10 and 0.34$^\circ$ (Tab.~\ref{tab:supp_camdiff}).
On Everyday4D the median is also 0.34$^\circ$, but a few clips give a heavier tail (90th percentile 4.20$^\circ$, and the largest centre differences), while on DyCheck the median is 1.42$^\circ$.
DyCheck therefore has the largest median rotation difference, which affects every pose-free method on this dataset (\cref{supp:dycheck_analysis}).

\subsection{Posed versus Pose-Free Cameras on TUM}
\label{supp:tum}

\begin{table*}[!t]
\centering
\small
\caption{Posed versus pose-free results on TUM. For each method we report PSNR, SSIM and LPIPS with the dataset (motion-capture) cameras (posed) and with estimated cameras (pose-free), the change from posed to pose-free, and the number of clips (out of 8) on which the pose-free PSNR is higher. In the pose-free setting, NeoVerse and \method estimate their own cameras, and 4DGT, MoVieS and C4G use our estimated cameras. In Tab.~\ref{tab:feedforward_comparison}, \method scores higher on TUM with estimated cameras than with the dataset cameras. This table shows that every method scores higher with the estimated cameras, and MoVieS, NeoVerse and \method do so on all eight clips, so the gain is not specific to our method.}
\label{tab:supp_tum}
\vspace{-6pt}
\resizebox{0.9\linewidth}{!}{%
\begin{tabular}{lcccccccccc}
\toprule
 & \multicolumn{3}{c}{Posed} & \multicolumn{3}{c}{Pose-free} & \multicolumn{3}{c}{Change} & \\
\cmidrule(lr){2-4}\cmidrule(lr){5-7}\cmidrule(lr){8-10}
Method & PSNR$\uparrow$ & SSIM$\uparrow$ & LPIPS$\downarrow$ & PSNR$\uparrow$ & SSIM$\uparrow$ & LPIPS$\downarrow$ & PSNR & SSIM & LPIPS & Clips \\
\midrule
4DGT~\cite{xu2025_4dgt}           & 18.37 & 0.601 & 0.339 & 18.58 & 0.608 & 0.330 & $+$0.22 & $+$0.007 & $-$0.009 & 6 \\
MoVieS~\cite{lin2026_movies}      & 20.09 & 0.690 & 0.202 & 21.86 & 0.782 & 0.151 & $+$1.77 & $+$0.092 & $-$0.051 & 8 \\
C4G~\cite{kim2026_c4g}            & 18.61 & 0.569 & 0.405 & 18.70 & 0.571 & 0.406 & $+$0.09 & $+$0.002 & $+$0.001 & 5 \\
NeoVerse~\cite{yang2026_neoverse} & 21.58 & 0.717 & 0.181 & 23.30 & 0.774 & 0.156 & $+$1.72 & $+$0.057 & $-$0.025 & 8 \\
\method                           & 20.74 & 0.724 & 0.192 & 24.21 & 0.832 & 0.143 & $+$3.47 & $+$0.108 & $-$0.049 & 8 \\
\bottomrule
\end{tabular}}
\end{table*}

In Tab.~\ref{tab:feedforward_comparison}, \method scores higher on TUM in the pose-free setting than in the posed setting (24.21 vs.\ 20.74\,dB), although the posed setting uses the dataset (motion-capture) cameras.
We test whether this holds for every method by running each method with both camera sets on the clips, inputs, targets and scorer of Tab.~\ref{tab:feedforward_comparison}.
In the pose-free setting, NeoVerse (VGGT) and \method (Pi3X) estimate their own cameras, and 4DGT, MoVieS and C4G, which cannot estimate cameras, receive our Pi3X cameras.
The posed numbers of 4DGT, MoVieS, C4G and \method and the pose-free numbers of NeoVerse and \method are those of Tab.~\ref{tab:feedforward_comparison}.

Every method scores higher with estimated cameras (Tab.~\ref{tab:supp_tum}).
MoVieS and NeoVerse gain 1.77 and 1.72\,dB and improve on all eight clips, as does \method ($+$3.47\,dB), and 4DGT and C4G gain 0.22 and 0.09\,dB.
SSIM also improves for every method, and LPIPS for every method except C4G, whose LPIPS changes by only 0.001.
The estimated cameras differ from the motion-capture cameras by 0.5 to 2.2\,cm in centre and by 0.18 to 0.42$^\circ$ in rotation per clip, and at our resolution 0.4$^\circ$ already shifts the image by about 4 pixels.
One possible explanation is timing or calibration error in the motion-capture poses, which estimating the cameras from the images themselves would avoid.
The higher pose-free rendering scores on TUM therefore hold for all tested methods and are not specific to \method.

\section{Datasets}
\label{supp:datasets}
\subsection{Everyday4D Statistics}
\label{supp:everyday4d_stats}

\begin{table*}[!t]
\centering
\caption{Everyday4D clips: indoor or outdoor, main subject, number of movers, largest camera rotation ($^\circ$) and translation (relative to scene depth), moving area (\% of the frame), subject image speed (px/s), and source licence (PDM: Public Domain Mark). Most clips combine large camera motion with clearly moving subjects.}
\label{tab:supp_e4d_clips}
\vspace{-6pt}
\resizebox{\textwidth}{!}{%
\begin{tabular}{@{}llllccccrl@{}}
\toprule
ID & Scene & In/Out & Subject & Movers & Rot.\,($^\circ$) & Transl. & Area\,(\%) & Speed\,(px/s) & Source, licence \\
\midrule
E01 & street, motorcycle ride & out & vehicle & 1 & 151.5 & 0.266 & 9.8 & 152.5 & Flickr, CC BY-SA 2.0 \\
E02 & table tennis hall & in & people & 2 & 0.8 & 0.003 & 8.2 & 27.5 & Flickr, CC BY 2.0 \\
E03 & desert, RC truck & out & vehicle & 1 & 57.9 & 0.132 & 3.0 & 359.2 & Flickr, PDM 1.0 \\
E04 & street at night, longboarder & out & people & 1 & 34.7 & 0.010 & 4.2 & 60.2 & Flickr, CC BY 4.0 \\
E05 & fairground pendulum ride & out & machine & 1 & 52.3 & 0.037 & 18.8 & 68.4 & Flickr, CC0 1.0 \\
E06 & bar, cocktail making & in & people & 1 & 9.5 & 0.147 & 50.9 & 56.5 & Flickr, CC0 1.0 \\
E07 & savanna, giraffe & out & animal & 1 & 25.6 & 0.019 & 5.6 & 21.6 & Flickr, CC BY-SA 2.0 \\
E08 & museum, humanoid robot & in & machine & 1 & 36.4 & 0.048 & 45.5 & 434.4 & Flickr, CC BY 2.0 \\
E09 & museum, humanoid robot & in & machine & 1 & 26.5 & 0.044 & 32.3 & 98.2 & Flickr, CC BY 2.0 \\
E10 & forest trail, hiker & out & people & 1 & 16.8 & 0.535 & 12.9 & 222.6 & Flickr, CC BY-SA 2.0 \\
E11 & parking lot, motorbike and pedestrian & out & vehicle & 2 & 44.9 & 0.031 & 24.4 & 95.1 & Flickr, CC BY-SA 2.0 \\
E12 & amusement park, roller coaster & out & machine & 1 & 26.0 & 0.045 & 6.2 & 88.4 & Flickr, CC BY 2.0 \\
E13 & skate bowl, two skaters & out & people & 2 & 12.8 & 0.015 & 8.3 & 158.4 & Flickr, CC BY 2.0 \\
E14 & bush, baby elephant & out & animal & 1 & 13.5 & 0.036 & 30.1 & 40.9 & Flickr, CC BY 2.0 \\
E15 & park, bubble football & out & people & 4 & 2.8 & 0.004 & 16.7 & 23.8 & Flickr, CC BY 2.0 \\
E16 & field kitchen, crowd & in & people & 8 & 20.9 & 0.033 & 31.9 & 61.3 & Flickr, CC BY 4.0 \\
E17 & room, cyclist & in & people & 1 & 51.4 & 0.048 & 13.4 & 71.5 & Flickr, CC BY 2.0 \\
E18 & living room, cat & in & animal & 1 & 27.3 & 0.072 & 7.3 & 88.9 & Flickr, CC BY-SA 4.0 \\
E19 & sports hall, basketball & in & people & 10 & 11.9 & 0.004 & 6.0 & 72.7 & Flickr, CC BY 2.0 \\
E20 & skate bowl, skater & out & people & 1 & 30.6 & 0.017 & 5.8 & 165.7 & Flickr, CC BY-SA 2.0 \\
E21 & garden path, toddler & out & people & 1 & 38.2 & 0.948 & 41.7 & 132.9 & Flickr, CC BY-SA 2.0 \\
E22 & show jumping, horse and rider & out & animal & 1 & 49.6 & 0.016 & 12.2 & 164.4 & Flickr, CC BY-SA 2.0 \\
E23 & farm, goats & out & animal & 2 & 19.2 & 0.023 & 7.3 & 57.7 & Flickr, CC BY 2.0 \\
E24 & campfire close-up & out & fire & 1 & 1.3 & 0.021 & 96.9 & 5.7 & Flickr, CC BY-SA 4.0 \\
E25 & ice rink, hockey & in & people & 4 & 5.5 & 0.004 & 3.2 & 91.4 & Flickr, PDM 1.0 \\
E26 & yard, motorcycle & out & vehicle & 1 & 15.8 & 0.082 & 3.8 & 104.1 & Flickr, CC BY-SA 2.0 \\
E27 & arena, monster trucks & in & vehicle & 3 & 27.0 & 0.017 & 8.3 & 68.8 & Flickr, CC BY 2.0 \\
E28 & skatepark (aerial), skaters & out & people & 6 & 4.3 & 0.224 & 4.1 & 41.4 & Flickr, CC BY 2.0 \\
E29 & gym, boxing class & in & people & 6 & 3.7 & 0.009 & 12.6 & 38.8 & Flickr, CC BY-SA 2.0 \\
E30 & pedestrian mall, guitarist & out & people & 1 & 7.9 & 0.005 & 13.8 & 51.3 & Flickr, CC BY-SA 2.0 \\
\bottomrule
\end{tabular}}
\end{table*}

Existing dynamic benchmarks such as DyCheck, NVIDIA and TUM have few scenes and little camera motion, and NVIDIA's input camera is static.
We therefore propose Everyday4D, 30 casual videos (19 outdoor, 11 indoor) with large camera motion and varied moving content, to evaluate 4D reconstruction in the wild.
We started from 107 Creative-Commons videos, chose for each one window and one square crop with the largest camera motion that keeps the subject in view, and removed clips with cuts, overlays or unsuitable content.

\paragraph{Per-clip statistics.}
Tab.~\ref{tab:supp_e4d_clips} describes each clip.
\emph{Movers} is the number of moving objects, counted by eye.
\emph{Rot.} is the largest rotation between any two input cameras, and \emph{Transl.} is the largest distance between any two input cameras divided by the median scene depth; since Everyday4D has no ground-truth poses, both use our Pi3X~\cite{wang2026pi} cameras.
\emph{Area} is the mean share of the frame covered by the dynamic mask, and \emph{Speed} is the median image motion of subject points between consecutive input frames, tracked with CoTracker3~\cite{karaev2025cotracker3} at $518\times518$.

The camera rotates by a median of 23.3$^\circ$ (up to 151.5$^\circ$) and moves by a median of 0.032 depth units (up to 0.948); most clips rotate by at least 10$^\circ$ or move by at least 0.10 depth units, and six clips with a nearly static camera are kept for their subject motion.
The subjects move at a median of 72.1\,px/s and cover a median of 11.0\,\% of the frame, and 11 clips have two or more movers.
Everyday4D therefore tests reconstruction under the large camera and object motion of casual videos.

\subsection{Everyday4D Provenance, Licenses, and Ethics}
\label{supp:everyday4d_license}

\begin{table}[!ht]
\centering
\caption{Licences of the 30 Everyday4D clips. All licences allow redistribution and adaptation.}
\label{tab:supp_e4d_licences}
\vspace{-6pt}
\small
\begin{tabular}{@{}lr@{}}
\toprule
Licence & Clips \\
\midrule
CC BY 2.0 & 12 \\
CC BY-SA 2.0 & 10 \\
CC BY 4.0 & 2 \\
CC BY-SA 4.0 & 2 \\
CC0 1.0 & 2 \\
Public Domain Mark 1.0 & 2 \\
\bottomrule
\end{tabular}
\end{table}

Every Everyday4D clip is a short excerpt of a video posted publicly on Flickr under an open licence, which we checked on its source page (Tab.~\ref{tab:supp_e4d_licences}).
The release gives one attribution and one licence per clip, and frames from share-alike clips keep the same licence.
We recorded no new videos and did not interact with the people shown.
Some clips show identifiable people in public settings; we release only cropped and resampled frames and remove any clip on request by its uploader or a person shown.

\subsection{Training Data Selection}
\label{supp:training_data}

\begin{table}[!ht]
\centering
\caption{Training sources (102,599 clips from 27 datasets; S: synthetic, St: static scene without moving objects). SpatialVID, Pexels, Kinetics, SA-V and Stereo4D give most clips, and the other datasets add egocentric, hand-object, animal and synthetic content.}
\label{tab:supp_train_sources}
\vspace{-6pt}
\resizebox{\linewidth}{!}{%
\begin{tabular}{@{}lrrc@{}}
\toprule
Source & Clips & \% & Type \\
\midrule
SpatialVID~\cite{wang2025spatialvid} & 34,359 & 33.49 & \\
Pexels (HumanVid~\cite{wang2024_humanvid} / MiraData~\cite{ju2024_miradata} subsets) & 21,471 & 20.93 & \\
Kinetics~\cite{kay2017kinetics} (incl.\ Kinetics-400 extra) & 11,294 & 11.01 & \\
SA-V~\cite{ravi2025sam2} & 7,164 & 6.98 & \\
Stereo4D~\cite{jin2025stereo4d} & 6,491 & 6.33 & \\
DL3DV~\cite{ling2024_dl3dv} & 3,041 & 2.96 & St \\
Nymeria~\cite{ma2024_nymeria} & 2,608 & 2.54 & \\
OmniWorld-Game~\cite{zhou2026_omniworld} & 2,003 & 1.95 & S \\
MultiCamVideo~\cite{bai2025_recammaster} & 1,990 & 1.94 & S \\
Charades~\cite{sigurdsson2016_charades} & 1,677 & 1.63 & \\
Ego-Exo4D~\cite{grauman2024_egoexo4d} & 1,490 & 1.45 & \\
EPIC-Fields~\cite{tschernezki2023_epicfields} & 1,368 & 1.33 & \\
BEDLAM2~\cite{tesch2025_bedlam2} & 1,280 & 1.25 & S \\
ActivityNet~\cite{heilbron2015_activitynet} & 1,250 & 1.22 & \\
DynPose-100K~\cite{rockwell2025_dynpose} & 795 & 0.77 & \\
YouTube-VIS 2019~\cite{yang2019_ytvis} & 736 & 0.72 & \\
HOI4D~\cite{liu2022_hoi4d} & 623 & 0.61 & \\
MammalNet~\cite{chen2023_mammalnet} & 533 & 0.52 & \\
Charades-Ego~\cite{sigurdsson2018_charadesego} & 456 & 0.44 & \\
CoP3D~\cite{sinha2023_cop3d} & 437 & 0.43 & \\
EgoBody~\cite{zhang2022_egobody} & 332 & 0.32 & \\
BEDLAM~\cite{black2023_bedlam} & 293 & 0.29 & S \\
CO3Dv2~\cite{reizenstein2021_co3d} & 284 & 0.28 & St \\
Dynamic Replica~\cite{karaev2023_dynamicstereo} & 263 & 0.26 & S \\
Syn4D~\cite{jiang2026_syn4d} & 225 & 0.22 & S \\
PointOdyssey~\cite{zheng2023_pointodyssey} & 130 & 0.13 & S \\
ScanNet~\cite{dai2017_scannet} & 6 & 0.01 & St \\
\midrule
Total & 102,599 & 100 & \\
\bottomrule
\end{tabular}}
\end{table}

We train on 102,599 clips from 27 datasets (Tab.~\ref{tab:supp_train_sources}).
Each clip has 27 frames spaced $4/29.97$\,s apart (3.47\,s), center-cropped to a square.
A clip is kept only if it shows real object motion: we compute optical flow~\cite{kroeger2016_dis} between consecutive frames and require pixels on detected objects~\cite{liu2024_groundingdino} that move inconsistently with the camera, so that camera motion alone never passes.
We also remove clips with cuts, overlays or black bars, near-duplicate clips, and clips whose dynamic masks miss a visible person or animal, and we cap street and driving clips at 20\,\% of the real clips.
We add 3,331 static clips (DL3DV, CO3Dv2 and ScanNet) with empty masks, so that the model also sees scenes without motion.
No evaluation dataset is a training source, and no validation clip or its source video enters training.

\subsection{Evaluation Scenes}
\label{supp:eval_scenes}

\begin{table*}[!t]
\centering
\caption{Evaluation protocol per dataset. Inputs are every other frame of a 63-frame window at 30\,fps (Sec.~\ref{sec:exp_feedforward}), and all methods are scored on the same targets at the same resolution.}
\label{tab:supp_eval_scenes}
\vspace{-6pt}
\resizebox{\textwidth}{!}{%
\begin{tabular}{@{}lclllrl@{}}
\toprule
Dataset & Scenes & Inputs per scene & Targets per scene & Target type & Total targets & Resolution \\
\midrule
DyCheck~\cite{gao2022monocular} & 6 & 32 frames of camera 0 & 32 views of cameras 1, 2 at input times & held-out view & 192 & $504\times504$ \\
NVIDIA~\cite{yoon2020novel} & 7 & 32 frames of camera 0 & 96 views of cameras 1, 2, 3 at input times & held-out view & 672 & $504\times504$ \\
TUM fr3~\cite{sturm2012benchmark} & 8 & 32 frames & 31 in-between frames, same camera & in-between time & 248 & $504\times504$ \\
Everyday4D & 30 & 32 frames & 31 in-between frames, same camera & in-between time & 930 & $518\times518$ \\
\bottomrule
\end{tabular}}
\end{table*}

Tab.~\ref{tab:supp_eval_scenes} lists the inputs and targets of each evaluation dataset.
On DyCheck we use apple, block, paper-windmill, space-out, spin and teddy, with camera 0 as input and cameras 1 and 2 as targets at input times, scored inside the covisibility masks.
On NVIDIA we use Balloon1, Balloon2, Jumping, Playground, Skating, Truck and Umbrella; since camera 0 is static, we test cameras 1 to 3 at input times, as in~\cite{stearns2024_marbles,wang2025_shape}.
On TUM we use the eight freiburg3 sitting and walking sequences, and on TUM and Everyday4D the 31 in-between frames of the same moving camera are the targets.
In the posed setting, all methods use the same Everyday4D cameras, estimated with MegaSaM~\cite{li2025megasam} from the input and held-out frames and refined with bundle adjustment (Sec.~\ref{sec:exp_datasets}).
The scene-specific comparison (Tab.~\ref{tab:ttr_comparison}) uses the DyCheck, NVIDIA, TUM and Everyday4D scenes with the same inputs and targets.
For checkpoint selection only, we use 48 held-out validation clips from 21 training sources; no main-paper result uses this set.

\section{Implementation Details}
\label{supp:implementation}
\subsection{Geometry Backbone}
\label{supp:backbone}
We use the frozen Pi3X geometry model~\cite{wang2026pi}, which runs once per clip on all input frames at $518\times518$.
From it we read the camera poses, per-pixel depth and confidence, the tokens of its last two decoder layers (2,048 channels per $14\times14$ patch), and the 64-channel last feature of its point head.
The focal length is fitted in closed form, all cameras are expressed relative to the first view, and the scene scale is normalized.
The input cameras are then refined with a flow-based bundle adjustment on static pixels.

\subsection{Architecture and Training}
\label{supp:training}
\paragraph{Anchors and splatting.}
We sample 75K static anchors per clip from all static pixels, weighting each 3D point by the inverse of the number of frames that see it, and about 8K dynamic anchors per frame on a regular grid inside the dynamic mask.
Each anchor takes the confidence-weighted mean of the backbone features of its 8 nearest dense points in 3D.
Anchor features are splatted bilinearly onto $512\times512$ planes with confidence weights; static coordinates are first warped per axis by their empirical distribution, so that dense regions get more texels.
The dynamic planes of a frame are splatted in the tracked box of Eq.~\ref{eq:tracked_box}.

\paragraph{Feature predictor.}
The pointwise encoder maps the pooled features, a Fourier encoding of the anchor position and, for appearance, an embedding of the anchor colour to displacement and appearance features with 8 channels per plane, using 12 layers of width 1024.
Static appearance features then pass through 4 local 3D attention blocks, in which each anchor attends to its 16 nearest static anchors.
The cross-plane transformer cuts the three planes into $16\times16$ patches (3,072 tokens) and processes them with 11 blocks of width 704.
The predictor has 98.31M parameters.

\paragraph{Decoder.}
Five MLPs of width 256 decode $K=10$ Gaussians per anchor (colour, rotation, offset, opacity and scale), 101,010 parameters in total; colour, opacity and rotation also take the viewing direction.

\paragraph{Optimization.}
We use Muon~\cite{jordan2024_muon,liu2025_muonscalable} for the transformer and encoder blocks, AdamW for the other predictor parameters and Adam for the decoder, with gradient clipping at norm 1.0, QK-Clip~\cite{kimiteam2025_kimik2} in the cross-plane transformer, and BF16 training.
We train for 125,000 updates on 102,599 clips, supervising 13 of the 27 frames of each clip per update, and use the weight average of the last two checkpoints.
Training takes about 10 days on four NVIDIA RTX A6000 GPUs.

\subsection{Training Objective}
\label{supp:losses}
The image loss $\mathcal L_{\mathrm{img}}$ of Eq.~\ref{eq:losses}, which includes the temporal plane term $\mathcal L_{tc}$, is combined with regularizers on scale, opacity and the dynamic masks:
\begin{equation}
\begin{aligned}
\mathcal L ={}& \mathcal L_{\mathrm{img}} + 0.01\,\mathcal L_{\mathrm{scale}} + 3\,\mathcal L_{\mathrm{bound}} + w_{op}(n)\,\mathcal L_{\mathrm{opacity}} \\
 &+ 10^{-3}\big(\mathcal L_{\mathrm{anchor}} + \mathcal L_{\mathrm{slot}} + \mathcal L_{\mathrm{mask}}\big),
\end{aligned}
\label{eq:supp_full_loss}
\end{equation}
$\mathcal L_{\mathrm{scale}}$ penalizes large Gaussians, $\mathcal L_{\mathrm{bound}}$ penalizes scales near their upper limit, and $\mathcal L_{\mathrm{opacity}}$, switched on gradually, pushes opacities towards 0 or 1.
$\mathcal L_{\mathrm{slot}}$ keeps rarely used Gaussian slots trainable, $\mathcal L_{\mathrm{anchor}}$ keeps the anchor offsets small, and $\mathcal L_{\mathrm{mask}}$ keeps each dynamic Gaussian inside its frame's dynamic mask.

\subsection{Dynamic Segmentation}
\label{supp:segmentation}
Qwen3-VL-32B~\cite{bai2025qwen3vl} lists the people, animals, vehicles and objects they carry or ride in the clip, and SAM~3~\cite{carion2026sam3} tracks each listed object through all input frames.
Each track is then classified as moving or static from four cues: the VLM's answer, a 3D consistency test with the Pi3X depth and cameras, a 3D motion predictor~\cite{lin2026_movies}, and optical flow after removing the camera motion.
We add the shadows of moving objects, let the VLM check the result for missed movers, and clean the masks with small morphological operations.
The same pipeline and settings are used for every clip, and we release the benchmark masks.

\subsection{Track-Guided Interpolation}
\label{supp:interpolation}
To render a time between two input frames, CoTracker3~\cite{karaev2025cotracker3} tracks points on a 6-pixel grid inside the dynamic mask to the neighbouring frames.
Each track is lifted to a 3D displacement with the rendered depth of the dynamic Gaussians, and each Gaussian moves by the median displacement of its 8 nearest tracks.
The dynamic Gaussians of both neighbours are moved towards the target time and cross-faded as in Eq.~\ref{eq:track_guided}.
The tracks are stored in the bitstream at half-pixel precision and add about 0.04\,MB per clip.

\subsection{Compression Pipeline}
\label{supp:compression}
The decoder reads a plane only at the anchor positions, so the unread texels are filled smoothly from the read ones, which makes them cheap to code.
For each stream we apply an $8\times8$ channel transform, quantize to 10 bits, and tile the 24 channel images of a time step into one monochrome picture, which x265~\cite{multicoreware2026_x265} codes at constant QP.
Anchor positions are coded losslessly as octrees with an rANS entropy coder, and the decoder MLPs and cameras are compressed with LZMA.
The client decodes the four HEVC streams, inverts the quantization and the channel transform, and samples the planes at the decoded anchors.

\subsection{Test-Time Refinement}
\label{supp:ttr}
TTR starts from the feed-forward output of a clip and optimizes the triplanes and the decoder MLPs with Adam, while the backbone and predictor are not run again and the anchors stay fixed.
Each step renders one input frame and applies an L1, SSIM, scale and edge loss, plus a leave-one-out term that renders a frame from its two neighbours with the interpolation rule; only input frames are used.
We run 8,470 steps with a cosine learning-rate schedule; including preprocessing and the feed-forward pass, TTR takes 9.8\,min per scene (Tab.~\ref{tab:ttr_comparison}), most of it in these refinement steps.

\section{Limitations and Failure Cases}
\label{supp:limitations}
\method{} builds on frozen components: the Pi3X backbone, a VLM and SAM~3 for the dynamic masks, and CoTracker3 for in-between times.
Its quality therefore depends on their outputs, and errors in the anchors or in the static/dynamic split are not corrected later, also not by TTR.
Below we measure how sensitive \method is to such errors and describe its main failure cases.

\paragraph{Fast motion.}
Motion between two input frames is assumed to be linear, so very fast or non-rigid motion, or tracks lost to occlusion, can leave blur or ghosting at in-between times.

\paragraph{Degraded input.}
The training losses compare renderings with the recorded frames, and we do not model image degradations, so \method{} is not designed to remove them.
Dedicated methods address such input: motion blur with single-photon sensors~\cite{teja2025_photonsplat}, flare in driving videos~\cite{chandak2025_flaregs}, low light, haze and rain~\cite{gupta2024_gaura}, and underwater colour shifts~\cite{gupta2024_u2nerf}.

\subsection{Sensitivity to Upstream Errors}
\label{supp:sensitivity}

\begin{table}[!ht]
\centering
\caption{Change in PSNR (dB) relative to the clean input under camera and depth errors. Small camera and depth errors cost little, while large centre errors and per-pixel depth noise cost up to 3.3\,dB.}
\label{tab:supp_sens_camdepth}
\vspace{-6pt}
\resizebox{\linewidth}{!}{%
\begin{tabular}{llccc}
\toprule
 & Error & $\Delta$Dynamic & $\Delta$Static & $\Delta$Full \\
\midrule
Rotation
 & 0.5$^\circ$ & $-$0.53 & $-$0.11 & $-$0.19 \\
 & 1$^\circ$   & $-$0.70 & $-$0.17 & $-$0.28 \\
 & 2$^\circ$   & $-$1.85 & $-$0.88 & $-$1.12 \\
\midrule
Centre
 & 1\,\% & $-$1.29 & $-$0.70 & $-$0.83 \\
 & 2\,\% & $-$1.57 & $-$0.87 & $-$1.04 \\
 & 5\,\% & $-$3.84 & $-$2.57 & $-$2.93 \\
\midrule
Depth scale
 & $\times0.9$ & $-$1.87 & $-$0.94 & $-$1.19 \\
 & $\times1.1$ & $-$1.47 & $-$0.62 & $-$0.87 \\
\midrule
Depth shift
 & $-2\,\%$ & $-$0.34 & $-$0.09 & $-$0.16 \\
 & $+2\,\%$ & $-$0.26 & $-$0.04 & $-$0.10 \\
\midrule
Depth noise
 & 2\,\%  & $-$1.16 & $-$0.83 & $-$0.88 \\
 & 5\,\%  & $-$2.51 & $-$1.85 & $-$1.97 \\
 & 10\,\% & $-$3.86 & $-$3.15 & $-$3.27 \\
\bottomrule
\end{tabular}}
\end{table}

\begin{table}[!ht]
\centering
\caption{Change in PSNR (dB) relative to our masks under segmentation errors. Missing a mover is costly, while labelling a static object as a mover is harmless.}
\label{tab:supp_sens_seg}
\vspace{-6pt}
\resizebox{\linewidth}{!}{%
\begin{tabular}{lccc}
\toprule
Mask error & $\Delta$Dynamic & $\Delta$Static & $\Delta$Full \\
\midrule
Missed mover (largest)          & $-$6.06 & $-$0.76 & $-$2.91 \\
Missed mover (smallest)         & $-$2.73 & $+$0.02 & $-$1.26 \\
Static object labelled as mover & $-$0.06 & $+$0.09 & $+$0.05 \\
\bottomrule
\end{tabular}}
\end{table}

\begin{figure*}[!t]
\centering
\includegraphics[width=\linewidth]{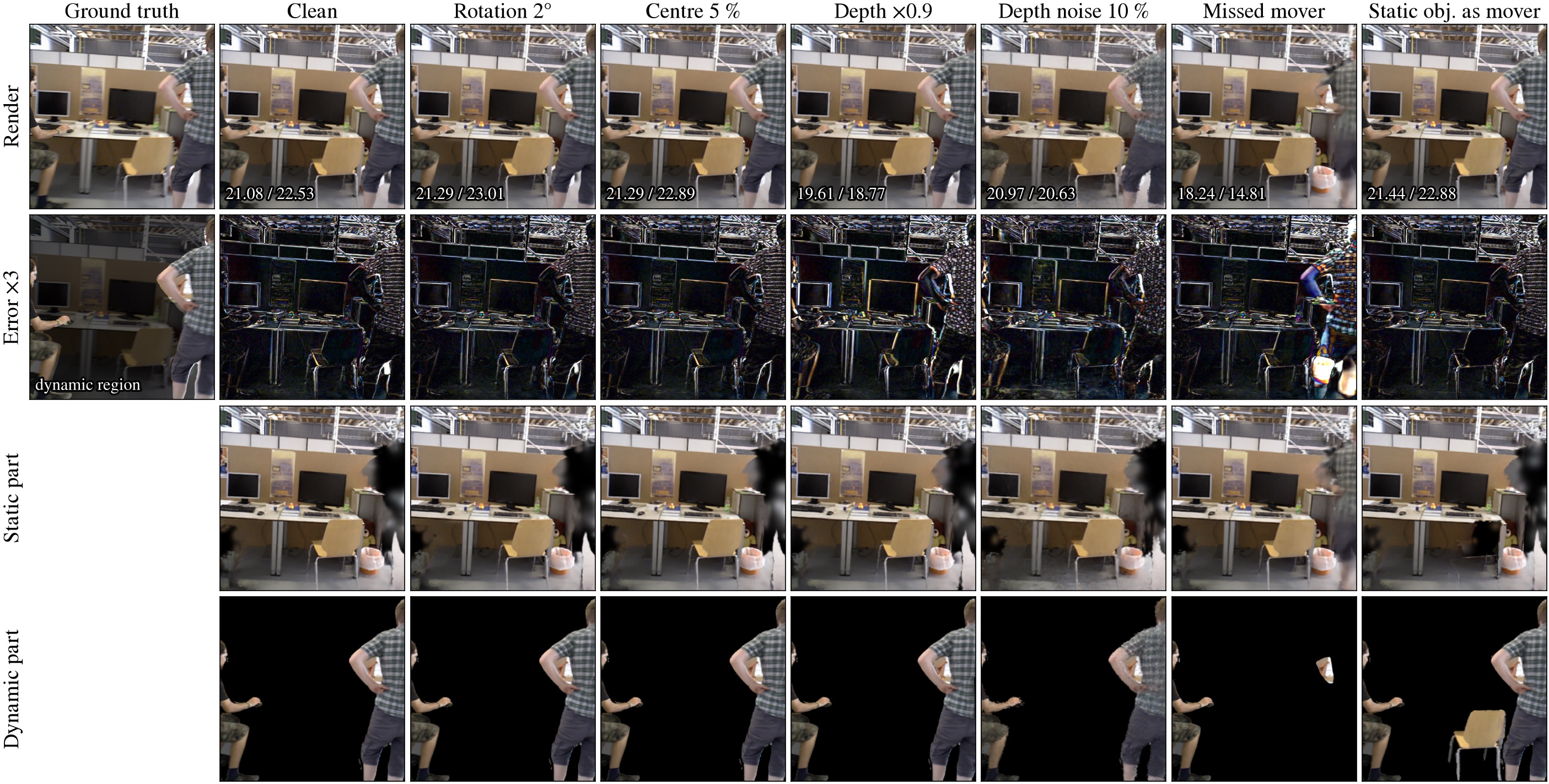}
\caption{Held-out view of TUM \emph{fr3/walking\_xyz} under each injected error. Rows: render, error ($\times3$), and the static and dynamic parts of the render; numbers are full-frame / dynamic-region PSNR. Small camera errors are repaired, depth noise adds speckle, and a missed mover becomes a blurred static ghost.}
\label{fig:supp_sens_tum}
\end{figure*}

\begin{figure*}[!t]
\centering
\includegraphics[width=0.88\linewidth]{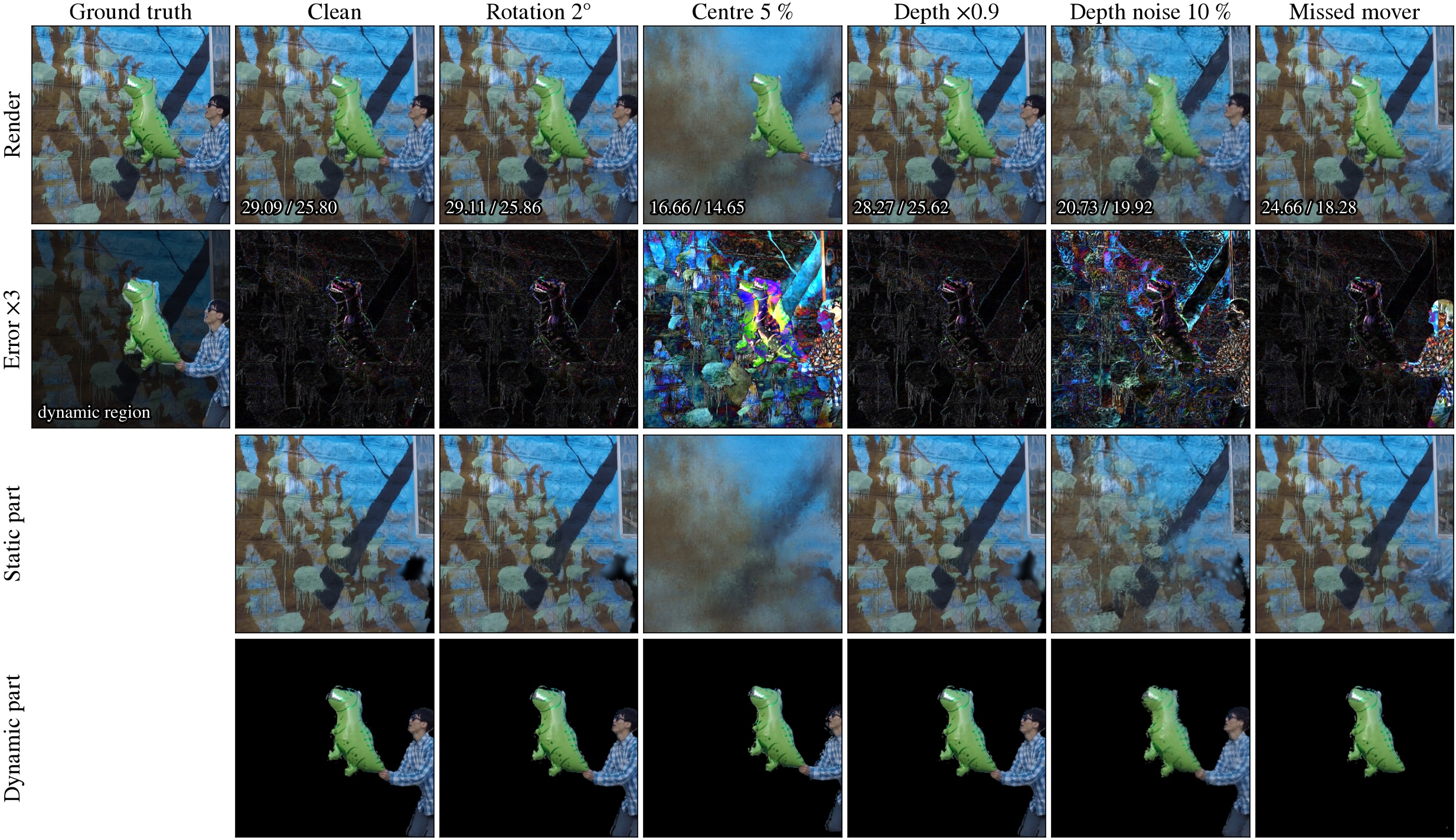}
\caption{Same as Fig.~\ref{fig:supp_sens_tum} for NVIDIA \emph{Balloon2} (static camera). A 5\,\% centre error blurs the background, and the missed person becomes a half-transparent ghost.}
\label{fig:supp_sens_nvidia}
\end{figure*}

\begin{figure*}[!t]
\centering
\includegraphics[width=0.42\linewidth]{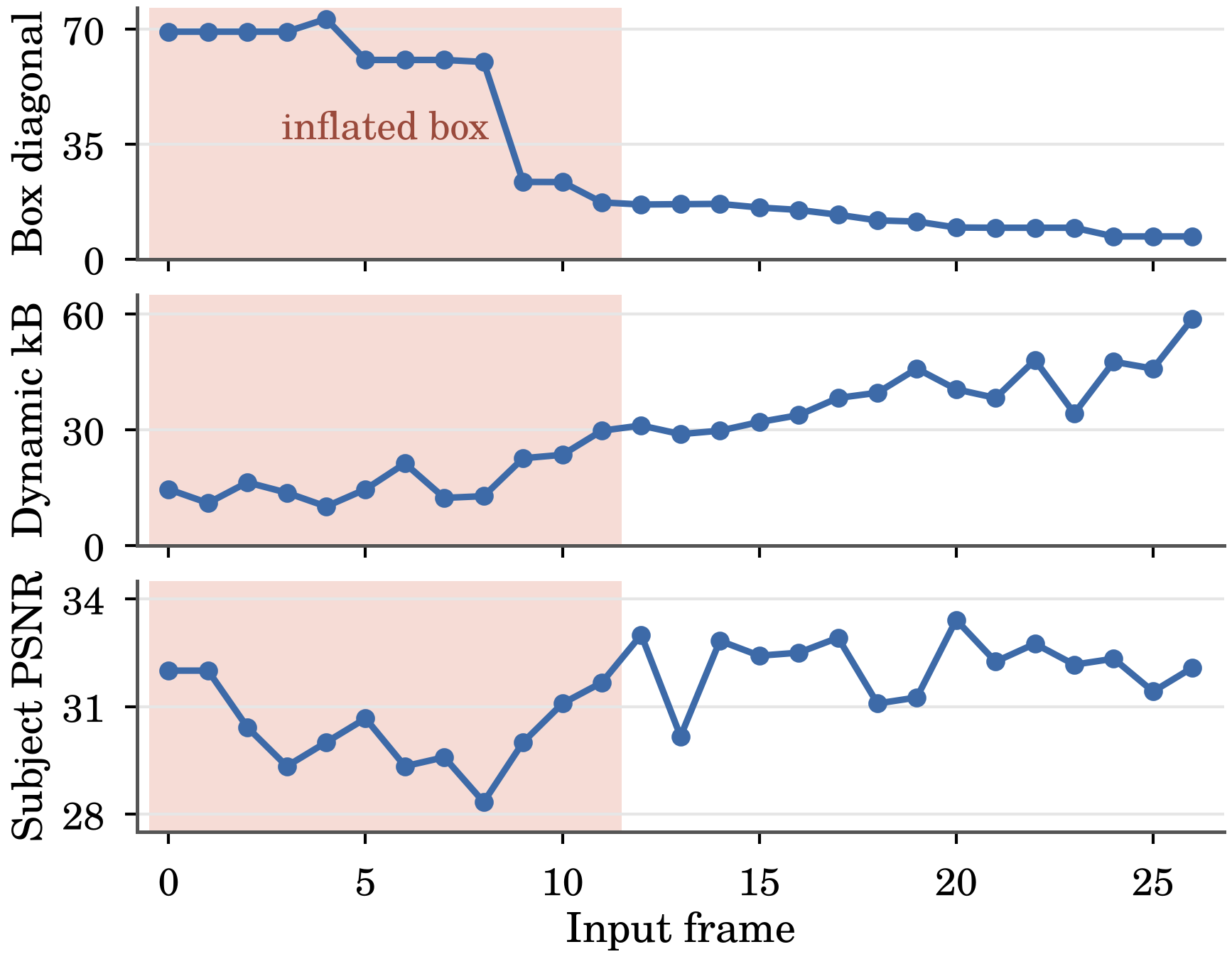}\hfill
\includegraphics[width=0.56\linewidth]{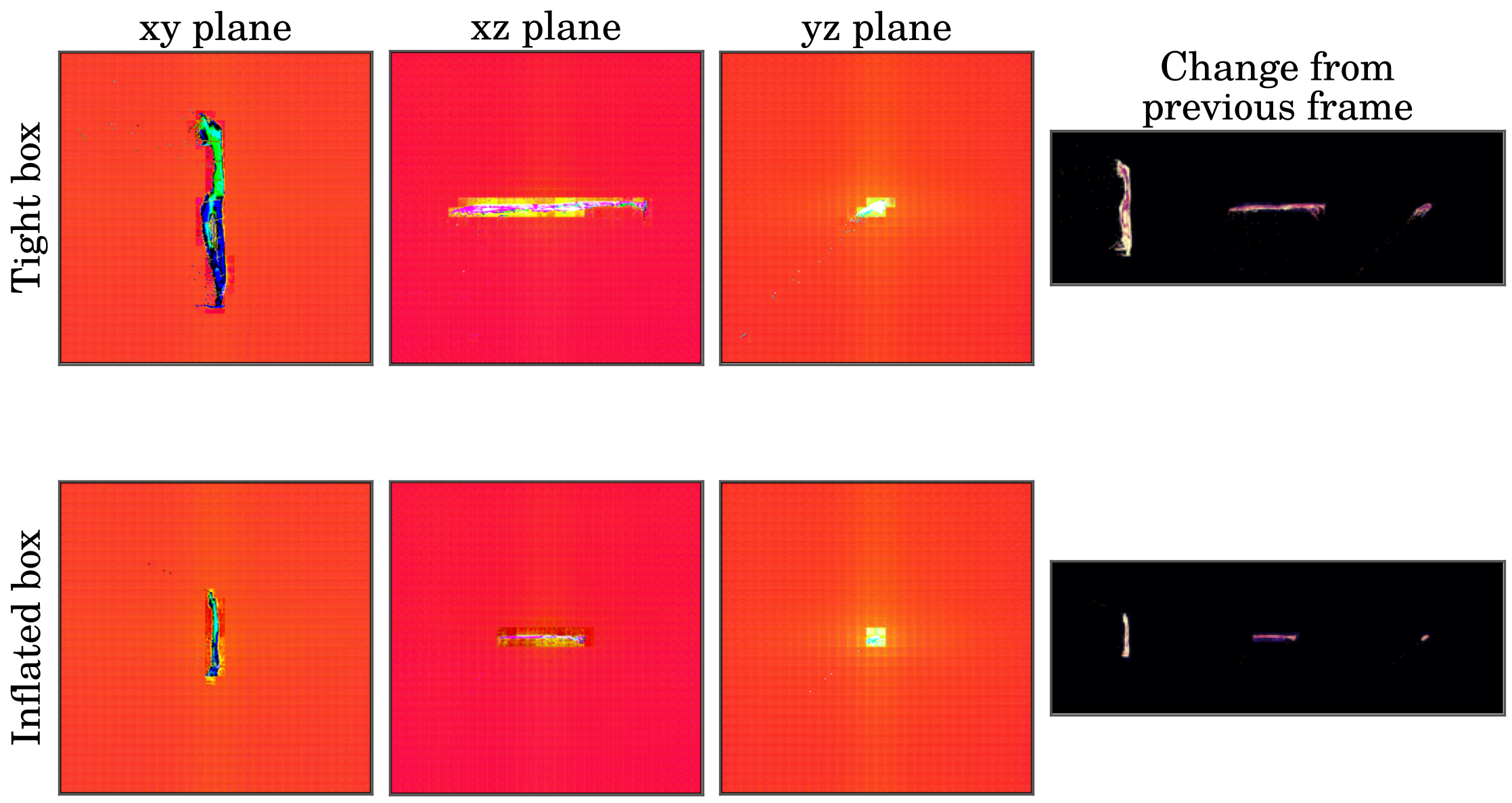}
\caption{Longboarder clip. Left: box diagonal, dynamic kB at QP\,27 and subject PSNR at QP\,27 per input frame (inflated frames shaded). Right: dynamic appearance planes of a tight-box frame (top) and an inflated-box frame (bottom), and their change from the previous frame. While the rider is far away, the box is long in depth, so the subject covers few texels and both its PSNR and its bytes drop.}
\label{fig:supp_box_failure}
\end{figure*}

\method relies on three upstream inputs: the cameras and depth from Pi3X~\cite{wang2026pi}, and the dynamic masks from the segmentation.
We test how sensitive it is to errors in these inputs.
On the 15 NVIDIA and TUM clips, we inject controlled errors into one input at a time, without retraining: we rotate or shift every camera, scale, shift or add noise to the depth, and remove movers from the masks or label static objects as movers.
We report the change in PSNR inside the dynamic region, in the static region and on the full frame, relative to the clean input.

Small camera errors cost little, 0.19\,dB at 0.5$^\circ$, because scene construction repairs the cameras with bundle adjustment; the larger losses come from clips where this repair fails, as for a 5\,\% centre error ($-2.93$\,dB, Tab.~\ref{tab:supp_sens_camdepth}).
Per-pixel noise is the most harmful depth error ($-3.27$\,dB at 10\,\%).
For the masks, removing the largest mover costs 6.06\,dB on the dynamic region, while labelling a static object as a mover is harmless (Tab.~\ref{tab:supp_sens_seg}); the mask ablation in Tab.~\ref{tab:ablations} likewise shows that shrinking the masks hurts more than expanding them.
A missed mover is reconstructed as static geometry and becomes a blurred ghost (Figs.~\ref{fig:supp_sens_tum} and~\ref{fig:supp_sens_nvidia}).
\method is therefore robust to small camera and depth errors, and its main weak point is movers missed by the masks.

\subsection{Number of Moving Objects}
\label{supp:num_objects}

\begin{table}[!ht]
\centering
\small
\caption{Everyday4D PSNR / LPIPS of \method grouped by the number of moving objects. Quality shows no consistent drop with more movers, and the 3+ group scores higher than the 1-mover group in both settings.}
\label{tab:supp_num_objects}
\vspace{-6pt}
\resizebox{\linewidth}{!}{%
\begin{tabular}{lccc}
\toprule
Setting & 1 mover (16) & 2 movers (5) & 3+ movers (9) \\
\midrule
Posed     & 23.80 / 0.227 & 24.76 / 0.171 & 24.23 / 0.166 \\
Pose-free & 21.65 / 0.251 & 20.51 / 0.253 & 24.54 / 0.148 \\
\bottomrule
\end{tabular}}
\end{table}

\method uses one tracked dynamic box per frame (Eq.~\ref{eq:tracked_box}), so all moving objects share one box.
We test whether quality drops when a clip has several moving objects.
We count the movers of each Everyday4D clip from its dynamic masks, checked by eye, and group the 30 clips into 1, 2 and 3+ movers (16, 5 and 9 clips); unlike the count in Tab.~\ref{tab:supp_e4d_clips}, this count separates people who touch each other.
We then compare the scores of \method from Tab.~\ref{tab:feedforward_comparison} across these groups.

The quality of \method shows no consistent drop with more movers (Tab.~\ref{tab:supp_num_objects}): the 3+ group scores higher than the 1-mover group in both settings, although it also contains many sports and crowd clips with a nearly static camera.
The lowest scores instead come from clips whose shared box is much larger than any single mover, such as an aerial skatepark with small skaters spread over the scene, which we study in \cref{supp:box_failure}.
The number of movers is therefore not the main source of error on Everyday4D.

\subsection{Bounding-Box Failure with Distant Subjects}
\label{supp:box_failure}

\begin{table}[!ht]
\centering
\small
\caption{Clips whose box grows within the clip: box diagonal (tightest / largest), and subject PSNR and dynamic kB per frame at QP27 on normal / inflated frames. When the box grows, the subject loses quality while its bytes drop.}
\label{tab:supp_box_failure}
\vspace{-6pt}
\resizebox{\linewidth}{!}{%
\begin{tabular}{lccc}
\toprule
Clip & Box diagonal & Subj.\ PSNR & Dyn.\ kB \\
\midrule
Longboarder, far to near & 8.6\,/\,73.2 & 32.13\,/\,30.35 & 39.4\,/\,17.2 \\
Horse with far flags     & 15.7\,/\,63.0 & 22.18\,/\,21.24 & 26.6\,/\,26.0 \\
Dog with stray mask      & 3.4\,/\,22.5 & 26.37\,/\,21.61 & 52.8\,/\,16.8 \\
Cyclist                  & 2.6\,/\,29.0 & 30.01\,/\,24.37 & 39.5\,/\,19.0 \\
\bottomrule
\end{tabular}}
\end{table}

All moving content of a frame shares one tracked box (Eq.~\ref{eq:tracked_box}).
If some dynamic anchors lie far from the subject, the box grows, and because the dynamic planes have a fixed $512\times512$ resolution, the subject gets fewer texels.
We study when this happens and what it costs.
We run the final feed-forward model on clips where the box grows within the clip.
For each frame we log the box size, the dynamic bytes at QP27 and the subject PSNR, and compare frames whose box is more than twice the clip's tightest boxes (inflated) with the other frames (normal).

When the box grows, the subject loses quality while its bytes drop (Tab.~\ref{tab:supp_box_failure}).
The subject PSNR falls by 1.8 to 5.6\,dB on the longboarder, dog and cyclist, because the subject covers only a small part of the planes (Fig.~\ref{fig:supp_box_failure}).
We observe four causes: a far subject whose predicted depth spreads along the viewing ray (longboarder), stray mask pixels or small far movers (flags, a mask fragment), mask-edge pixels with background depth (cyclist), and many movers spread over the scene (a dancing crowd and an aerial skatepark, whose box is large in every frame).
A large box therefore costs resolution rather than bitrate. Interacting and occluding movers are a related case, and several boxes or a learned box would remove this limit.

\end{document}